\documentclass{article}
\usepackage[a4paper, margin=2.2cm]{geometry}
\usepackage[english]{babel}

\usepackage{amsmath, amssymb, amsfonts}
\usepackage{booktabs}
\usepackage{tabularx}
\usepackage{enumitem}
\usepackage{tikz}
\usetikzlibrary{arrows.meta, positioning, calc, fit, backgrounds, decorations.pathreplacing}
\usepackage{xcolor}
\usepackage{hyperref}

\definecolor{primary}{HTML}{1B365D}
\definecolor{accent}{HTML}{2B5B84}
\definecolor{darkgray}{HTML}{333333}

\hypersetup{
    colorlinks=true,
    linkcolor=primary,
    urlcolor=accent,
    citecolor=primary,
    pdftitle={LinTree: Hierarchical Tree Compression and Phase-Synchronized Prefixing for Constant-Cost Long-Context Inference}
}

\title{\textbf{LinTree}: Hierarchical Tree Compression and Phase-Synchronized Prefixing for Constant-Cost Long-Context Inference}
\author{
  \textbf{Elisabeth Fink} \\
  \footnotesize Middlesex University, Department of Computer Science\\
  \footnotesize The Burroughs, Hendon, London NW4 4BT, UK.\\
  \footnotesize \textbf{e.fink@mdx.ac.uk}}
\date{}

\begin{document}

\maketitle

\begin{abstract}
Deploying large language models (LLMs) on book-length documents, large codebases, and extended reasoning traces is central to modern AI workflows. However, standard Transformer attention scales quadratically in compute and linearly in memory, quickly overwhelming commodity GPUs as inputs grow. Existing linear-time alternatives force a difficult trade-off: state-space models must be pretrained from scratch, leaving behind existing open-weight ecosystems, while retrofit techniques---such as attention distillation or aggressive token pruning---either require expensive backbone fine-tuning or sacrifice exact factual recall over long contexts.

\textbf{\textsc{LinTree}} bridges this gap with a lightweight, plug-and-play linearization adapter that converts frozen open-weight models into constant-trunk-cost systems without modifying a single base parameter. Attached after the first layer, \textsc{LinTree} uses a query-guided hierarchical tree to compress arbitrarily long inputs into a fixed $256$-token prefix before the remaining layers run, keeping downstream backbone compute constant regardless of context length---a modular boundary that also supports split-compute deployments. Phase-synchronized positional indexing and a local copy-pointer mechanism preserve token order and verbatim recall without retraining the underlying model. Adapting a frozen 27B-parameter model takes $\sim 2.5$ hours ($1{,}000$ steps) on a single 80GB GPU using $8\text{K}$-token sequences. Evaluated across Gemma-3-27B-IT, Mistral-7B, and Qwen3-14B variants, \textsc{LinTree} extrapolates up to $128\text{K}$ tokens: where full-context baselines run out of memory or lose retrieval ability, it sustains high needle-in-a-haystack accuracy in under two seconds ($3.6\times$--$15.1\times$ faster), matches full-context single-document LongBench quality with lower perplexity, and resolves multi-hop entity and HashHop chains via lightweight iterative routing.

An interactive demonstration of the Gemma-3-1B variant is publicly available on \href{https://huggingface.co/spaces/emfink/LinTreeGemma1B}{Hugging Face Spaces}.
\end{abstract}

\section{Introduction}

Large language models have become remarkably capable, yet that capability has come at an unsustainable cost in infrastructure and scale. Modern Transformer models~\cite{vaswani2017attention} contain tens of billions of parameters, and serving them over long documents demands memory, compute, and electrical power far beyond what local devices---or even modest single-GPU workstations---can offer. The prevailing industry response has been brute-force centralization: routing every interaction to megawatt-scale data centres packed with multi-GPU clusters. Moving beyond hyperscale data centres requires resource-efficient alternatives capable of running large models over long contexts on commodity or single-accelerator hardware.

Addressing the quadratic $O(N_c^2)$ bottleneck of long-context self-attention has driven extensive research into kernel optimizations and sub-quadratic architectures. Hardware-aware kernels such as FlashAttention reduce high-bandwidth memory traffic, yet retain quadratic prefill compute and a linearly growing $O(N_c)$ key--value cache. On a single 80GB A100 GPU, even an optimized 27B-parameter backbone (Gemma-3-27B-IT~\cite{gemmateam2025gemma3}) collapses in retrieval accuracy by $32\text{K}$ tokens ($22.0\text{s}$ latency) and exhausts memory entirely at $64\text{K}$. Sub-quadratic alternatives bypass this scaling wall only by introducing steep trade-offs. Pretraining linear-time state-space architectures from scratch~\cite{gu2024mamba,dao2024transformers} abandons existing open-weight checkpoints, whereas distilling quadratic attention into linear or recurrent layers requires costly multi-GPU retraining and degrades exact associative recall~\cite{zhang2024lolcats,mcdermott2026lola}. Training-free key--value eviction and attention-sink methods still incur full prefill memory peaks or drop middle context~\cite{zhang2023h2o,xiao2024efficient,li2024snapkv}, while external retrieval trees~\cite{lewis2020retrieval,chen2023walking,sarthi2024raptor} and prompt pruning~\cite{jiang2024longllmlingua} discard surface tokens prior to encoding. Similarly, proportional soft-token compressors still grow prefix memory linearly~\cite{zhang2024activation,li2025admtree}, and fixed-slot gist encoders sacrifice lexical precision while disrupting Rotary Position Embedding (RoPE)~\cite{su2024roformer,chen2023extending,peng2024yarn} phase alignment when spliced mid-network~\cite{mu2023learning,chevalier2023adapting,ge2024incontext}.

An orthogonal strategy distributes the workload across devices via split learning~\cite{gupta2018distributed,vepakomma2018split}, cutting a network at an intermediate layer so early stages execute locally and deeper layers execute remotely. Recent adaptations bring split architectures to language models through split fine-tuning~\cite{lin2024splitlora,liu2026splitsurvey}, activation forwarding, speculative decoding~\cite{chen2023speculative}, and query routing~\cite{ding2024hybrid}. Conventional split methods, however, treat the cut boundary as a passive wire that forwards per-token activations one-for-one. Consequently, communication volume scales linearly as $O(N_c d_{\text{srv}})$ while the server trunk remains bottlenecked by $O(N_c^2)$ prefill and an $O(N_c)$ cache. Unlocking true long-context efficiency in a split paradigm requires transforming this passive cut boundary into an active compression interface that bounds downstream sequence length without retraining the heavy trunk or sacrificing exact token recall.

\begin{figure*}[t]
\centering
\resizebox{\textwidth}{!}{%
\begin{tikzpicture}[
    font=\sffamily\small,
    >=Latex,
    node distance=0.6cm and 0.9cm,
    frozen/.style={
        draw=blue!55!black,
        fill=blue!6,
        rounded corners=3pt,
        thick,
        align=center,
        minimum height=1.05cm,
        inner sep=5pt
    },
    frozen_heavy/.style={
        draw=blue!65!black,
        fill=blue!11,
        rounded corners=4pt,
        very thick,
        align=center,
        minimum height=2.35cm,
        minimum width=3.9cm,
        inner sep=6pt
    },
    trained/.style={
        draw=orange!80!black,
        fill=orange!12,
        rounded corners=3pt,
        very thick,
        align=center,
        minimum height=1.05cm,
        inner sep=5pt
    },
    tokbox/.style={
        draw=black!55,
        fill=gray!8,
        rounded corners=2pt,
        align=center,
        minimum height=0.8cm,
        inner sep=4pt,
        font=\sffamily\footnotesize
    },
    flow/.style={->, thick, draw=black!75},
    treeflow/.style={->, very thick, draw=orange!80!black},
    skipflow/.style={->, thick, dashed, draw=orange!75!black},
    badge_f/.style={
        fill=blue!65!black, text=white, rounded corners=1.5pt,
        inner xsep=3pt, inner ysep=1pt, font=\sffamily\tiny\bfseries
    },
    badge_t/.style={
        fill=orange!80!black, text=white, rounded corners=1.5pt,
        inner xsep=3pt, inner ysep=1pt, font=\sffamily\tiny\bfseries
    }
]

\node[tokbox, minimum width=2.5cm] (ctx) at (0, 2.1)
    {\textbf{Long History} $\mathbf{x}_{\text{ctx}}$\\{\scriptsize Up to $N_c = 128\text{K}$ tokens}};

\node[tokbox, minimum width=2.5cm] (span) at (0, -0.8)
    {\textbf{Active Span} $\mathbf{x}_{\text{span}}$\\{\scriptsize Tail ($B_{\text{tail}}{=}64$) + Query ($T$)}};

\node[trained, minimum width=2.7cm] (svd_in) at (3.4, 2.1)
    {\textbf{Spectral Subspace}\\{\scriptsize SVD Proj.\ ($d_{\text{local}}{=}2688$)}};
\node[badge_t] at ([yshift=1pt]svd_in.north) {PLUG-IN: TRAINED};

\node[trained, minimum width=3.5cm, minimum height=1.55cm] (graphtree) at (7.4, 2.1)
    {\textbf{Hierarchical Graph-Tree}\\{\scriptsize Multi-Resolution Pooling}\\[-1pt]
     {\scriptsize + Query-Routed Block Selection}};
\node[badge_t] at ([yshift=1pt]graphtree.north) {PLUG-IN: TRAINED};

\node[trained, minimum width=2.7cm] (prefix_proj) at (11.5, 2.1)
    {\textbf{Soft-Prefix Bridge}\\{\scriptsize $S_{\text{slots}}{=}256$ ($8{\times}32$ blocks)}};
\node[badge_t] at ([yshift=1pt]prefix_proj.north) {PLUG-IN: TRAINED};

\node[frozen, minimum width=2.7cm] (emb_in) at (3.4, -0.8)
    {\textbf{Gemma Embed} $\mathbf{W}_{\text{emb}}$\\{\scriptsize + Pre-Cut Tree Cond.}};
\node[badge_f] at ([yshift=1pt]emb_in.north) {FROZEN 27B};

\node[frozen, minimum width=2.9cm] (layer1) at (7.4, -0.8)
    {\textbf{Shallow Cut} ($L_c = 1$)\\{\scriptsize Gemma Layer 0}\\[-1pt]
     {\scriptsize\textit{Phase-Synced RoPE} ($+256$)}};
\node[badge_f] at ([yshift=1pt]layer1.north) {FROZEN 27B};

\node[trained, minimum width=2.7cm] (cut_bridge) at (11.5, -0.8)
    {\textbf{Subspace Cut Bridge}\\{\scriptsize Hybrid Gram + Tree Mix}};
\node[badge_t] at ([yshift=1pt]cut_bridge.north) {PLUG-IN: TRAINED};

\draw[densely dashed, very thick, red!70!black] (9.45, 3.25) -- (9.45, -1.85);
\node[fill=red!8, draw=red!70!black, rounded corners=2pt, inner sep=2.5pt,
      font=\sffamily\tiny\bfseries, text=red!75!black] at (9.45, 3.45)
      {SHALLOW SPLIT CUT ($L_c = 1$)};

\node[frozen_heavy] (server_trunk) at (15.8, 0.65)
    {\textbf{Gemma-3-27B-IT Trunk}\\
     {\footnotesize Layers $L_c \dots L{-}1$ ($d_{\text{srv}} = 5376$)}\\[3pt]
     {\scriptsize $\bullet$ \textbf{100\% Frozen Weights} (No LoRA)}\\[-1pt]
     {\scriptsize $\bullet$ \textbf{$O(1)$ Sequence:} $256 + 64 + T$ toks}\\[-1pt]
     {\scriptsize $\bullet$ \textbf{KV-Cached} 1-Token Decoding}};
\node[badge_f] at ([yshift=1pt]server_trunk.north) {STRICTLY FROZEN 27B BACKBONE};

\node[trained, minimum width=3.0cm, minimum height=1.35cm] (egress) at (20.3, 0.65)
    {\textbf{Egress Copy Decoder}\\{\scriptsize Local Subspace + Tree Attn}\\[-1pt]
     {\scriptsize + Gated Copy-Pointer}};
\node[badge_t] at ([yshift=1pt]egress.north) {PLUG-IN: TRAINED};

\node[frozen, minimum width=2.5cm] (lm_head) at (20.3, -1.35)
    {\textbf{LM Head} $\mathbf{W}_{\text{head}}$\\{\scriptsize + Pointer Logit Bias}};
\node[badge_f] at ([yshift=1pt]lm_head.north) {FROZEN 27B};

\draw[treeflow] (ctx.east) -- (svd_in.west);
\draw[treeflow] (svd_in.east) -- (graphtree.west);
\draw[treeflow] (graphtree.east) -- node[above, font=\sffamily\tiny\bfseries, text=orange!80!black] {256 slots} (prefix_proj.west);

\draw[skipflow] (span.north) |- ([yshift=-0.3cm]graphtree.south west)
    node[pos=0.72, above, font=\sffamily\tiny, text=orange!80!black] {query routing};

\draw[skipflow] (graphtree.south) -- (layer1.north)
    node[midway, right, font=\sffamily\tiny, text=orange!80!black] {tree cross-attn};
\draw[skipflow] (graphtree.south east) -- (cut_bridge.north west);

\draw[flow] (span.east) -- (emb_in.west);
\draw[flow] (emb_in.east) -- (layer1.west);
\draw[flow] (layer1.east) -- (cut_bridge.west);

\draw[treeflow] (prefix_proj.east) -| ([xshift=-0.35cm, yshift=0.45cm]server_trunk.west)
    -- ([yshift=0.45cm]server_trunk.west);
\draw[flow] (cut_bridge.east) -| ([xshift=-0.35cm, yshift=-0.45cm]server_trunk.west)
    -- ([yshift=-0.45cm]server_trunk.west);

\draw[flow] (server_trunk.east) -- node[above, font=\sffamily\tiny] {$\mathbf{H}_{\text{srv}}$} (egress.west);
\draw[flow] (egress.south) -- (lm_head.north);

\draw[skipflow] (graphtree.north) -- ++(0, 0.75) -| (egress.north)
    node[pos=0.25, above, font=\sffamily\tiny\bfseries, text=orange!80!black]
    {Retrieved Token Memory (Exact Copy-Pointer Supervision)};

\begin{scope}[on background layer]
    \node[draw=orange!55!black, fill=orange!4, dashed, rounded corners=6pt,
          fit=(svd_in) (graphtree) (prefix_proj), inner sep=9pt,
          label={[font=\sffamily\scriptsize\bfseries, text=orange!75!black, anchor=south west]north west:
          Plug-and-Play \textsc{LinTree} Graph-Tree Adapter (Trained in $\sim 2.5\text{h}$ on Single 80GB GPU; $128\text{K} \rightarrow 256$ Constant Prefix)}] (adapter_box) {};
\end{scope}

\node[draw=black!25, fill=gray!5, rounded corners=3pt, inner sep=5pt, font=\sffamily\scriptsize]
    at (10.2, -2.45) {
    \tikz\node[fill=blue!12, draw=blue!65!black, thick, rounded corners=1.5pt, minimum width=0.45cm, minimum height=0.28cm]{};~%
    \textbf{Frozen Gemma-3-27B-IT} (embeddings, Layer 0, Layers $1\dots L{-}1$, $\mathbf{W}_{\text{head}}$ --- zero gradient updates)
    \hspace{0.7cm}
    \tikz\node[fill=orange!15, draw=orange!80!black, very thick, rounded corners=1.5pt, minimum width=0.45cm, minimum height=0.28cm]{};~%
    \textbf{Trainable \textsc{LinTree} Modules} (spectral ingress, graph-tree retriever, cut/prefix bridges, copy egress)
};

\end{tikzpicture}%
}
\caption{Overview of the plug-and-play \textsc{LinTree} split architecture (Gemma-3-27B-IT variant). All pretrained 27B weights (blue) remain strictly frozen without backbone fine-tuning or LoRA. Only the lightweight \textsc{LinTree} adapter modules (orange) are trained, splitting off after shallow cut layer $L_c = 1$ to compress contexts of up to $128\text{K}$ tokens into a constant $S_{\text{slots}} = 256$ soft-prefix budget with phase-synchronized RoPE indexing and copy-pointer egress.}
\label{fig:lintree_arch}
\end{figure*}
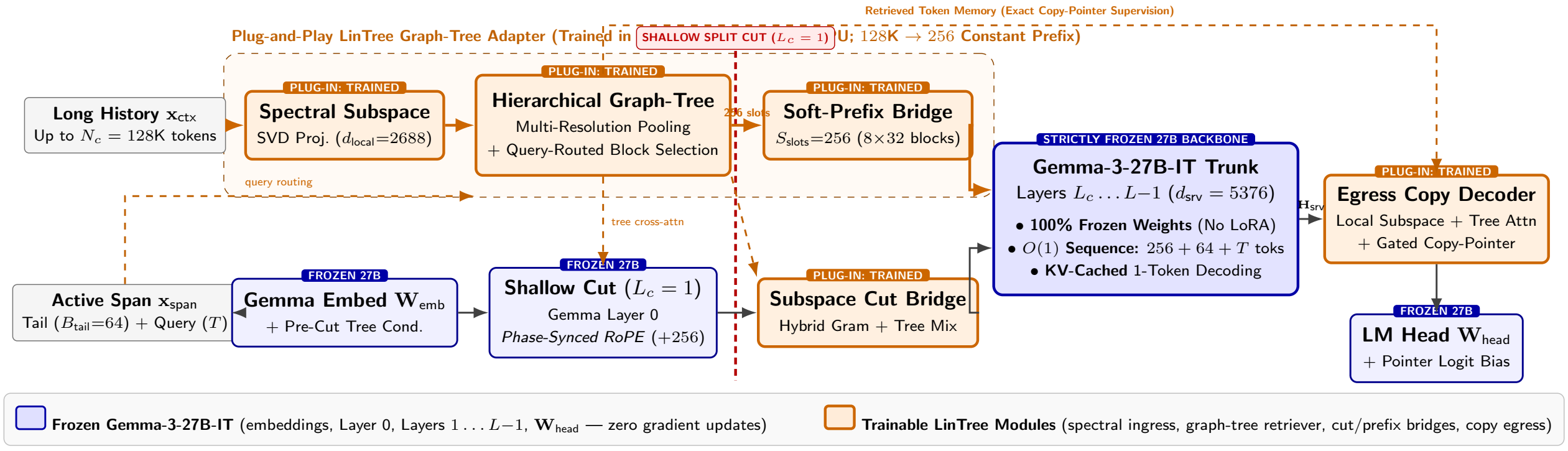

This paper introduces \textbf{\textsc{LinTree}} (Figure~\ref{fig:lintree_arch}), a plug-and-play split architecture that turns a shallow cut boundary ($L_c = 1$) into an active $O(1)$ compression and retrieval interface while keeping the base backbone strictly frozen---a mathematical cut identical whether executed on a single GPU or across a client--server link. Rather than forwarding raw per-token states, \textsc{LinTree} projects historical contexts into a rank-reduced spectral subspace and recursively pools up to $128\text{K}$ tokens through a query-conditioned hierarchical graph-tree~\cite{chen2023walking,sarthi2024raptor} into a constant budget of $S_{\text{slots}} = 256$ continuous soft-prefix tokens~\cite{li2021prefix,lester2021power} ($8 \times 32$ contiguous blocks) alongside a $64$-token local boundary window~\cite{xiao2024efficient}. Phase-synchronized RoPE indexing~\cite{su2024roformer} aligns positional rotations across the cut without modifying trunk weights, while a lightweight local egress decoder and gated copy-pointer~\cite{vinyals2015pointer,see2017get} restore exact token-level copying through the frozen language modeling head.

Trained in $\sim 2.5$ hours on a single 80GB A100 GPU on sequences up to $8\text{K}$ tokens---with zero gradient updates or LoRA adapters~\cite{houlsby2019parameter,hu2022lora} on the 27B trunk---\textsc{LinTree} extrapolates $16\times$ to $128\text{K}$ tokens ($512\times$ prefix compression), keeping server trunk compute and memory invariant with respect to context length. The primary contributions of this work are:
\begin{itemize}[noitemsep, topsep=3pt]
    \item \textbf{Resource-Bounded $O(1)$ Split Interface:} A plug-and-play shallow-cut ($L_c = 1$) hierarchical graph-tree adapter (\textsc{LinTree}) combining spectral subspace ingress, phase-synchronized RoPE soft-prefixing~\cite{li2021prefix,su2024roformer}, and copy-pointer egress~\cite{see2017get} on strictly frozen open-weight backbones.
    \item \textbf{Single-GPU $128\text{K}$ Scaling Without Clusters:} Roughly $2.5$ hours of single-accelerator training up to $8\text{K}$ tokens enables frozen Gemma-3-27B-IT~\cite{gemmateam2025gemma3} inference up to $128\text{K}$ tokens ($512\times$ prefix compression) in $1.93\text{s}$ on one 80GB GPU, bypassing the $32\text{K}$ degradation and $64\text{K}$ OOM wall of full attention.
    \item \textbf{Multi-Architecture \& Multi-Hop Characterization:} Controlled ablations and stress benchmarks across \textsc{LinTree} variants for Gemma-3-27B-IT~\cite{gemmateam2025gemma3}, Mistral-7B~\cite{jiang2023mistral}, and Qwen3-14B~\cite{qwen2025qwen3} covering needle depth~\cite{liu2024lost}, distractor density, multi-needle capacity~\cite{hsieh2024ruler}, iterative 2-hop and HashHop chaining~\cite{magic2024hashhop}, and LongBench QA~\cite{bai2024longbench}.
\end{itemize}

\section{Problem Formulation and System Overview}

In long-context inference, the dominant resource bottleneck stems from passing tens of thousands of historical prompt tokens through every layer of a multi-billion-parameter backbone, even though active generation operates over a comparatively small target window. Isolating the heavy trunk from raw document length requires intercepting the sequence early in the network and decoupling historical context encoding from active autoregressive decoding---without altering the pretrained weights that deeper layers rely on.

To formalize this boundary, let an autoregressive sequence over vocabulary $\mathcal{V}$ be partitioned into a long historical context $\mathbf{x}_{\text{ctx}} \in \mathcal{V}^{N_c}$ of length $N_c$ and an active target decoding window $\mathbf{x}_{\text{dec}} \in \mathcal{V}^{T}$ of length $T$ ($N_c \gg T$). A pretrained Transformer backbone~\cite{vaswani2017attention} $\mathcal{M}$ with $L$ layers and hidden dimension $d_{\text{srv}}$ (e.g., Gemma-3-27B-IT~\cite{gemmateam2025gemma3} with $d_{\text{srv}} = 5376$) is divided at a shallow cut depth $L_c \ll L$ into two asymmetric stages, keeping all pretrained weights strictly frozen:
\begin{itemize}[noitemsep, topsep=3pt]
    \item \textbf{Client / Adapter Stage (\textsc{LinTree}):} Absorbs the variable-length scaling cost locally by executing the initial $L_c$ Transformer layers alongside low-rank lexical ingress, query-conditioned hierarchical tree compression over $\mathbf{x}_{\text{ctx}}$, and boundary conditioning. On return from the trunk, a lightweight egress contextual copy decoder feeds into the frozen language modeling head $\mathbf{W}_{\text{head}} \in \mathbb{R}^{|\mathcal{V}| \times d_{\text{srv}}}$ to restore exact lexical recall.
    \item \textbf{Server / Trunk Stage ($\mathcal{M}_{\text{server}}$):} Executes the remaining $L - L_c$ frozen layers using unmodified KV-cached autoregressive attention, requiring zero gradient updates or server-side LoRA adapters~\cite{hu2022lora}.
\end{itemize}

Whereas conventional split or single-GPU execution propagates all $N_c$ tokens across the cut---incurring $O(N_c^2)$ trunk prefill compute and $O(N_c)$ KV-cache growth---\textsc{LinTree} condenses $\mathbf{x}_{\text{ctx}}$ at layer $L_c$ into a fixed budget of $S_{\text{slots}}$ soft-prefix tokens ($S_{\text{slots}} \ll N_c$) paired with a short contiguous boundary tail of length $B_{\text{tail}} \ll N_c$~\cite{xiao2024efficient}. Consequently, the effective sequence length entering the frozen trunk remains strictly invariant at $S_{\text{slots}} + B_{\text{tail}} + T$, bounding server-side compute, memory, and cross-boundary activation traffic to $O(1)$ with respect to $N_c$.

\section{\textsc{LinTree} Architecture}

Turning a shallow cut layer into a fixed-budget interface without altering trunk weights introduces three coupled challenges: condensing tens of thousands of historical tokens without exhausting local memory, injecting the compressed states into the frozen server layers without corrupting positional phase alignment, and recovering fine-grained lexical precision lost during continuous pooling. \textsc{LinTree} resolves each bottleneck through a modular three-stage pipeline spanning the cut boundary (Figure~\ref{fig:lintree_arch}). First, a low-rank spectral ingress and query-conditioned hierarchical tree compress $\mathbf{x}_{\text{ctx}}$ into a constant soft-prefix budget. Second, phase-synchronized RoPE indexing and local boundary conditioning align the compressed prefix seamlessly with the frozen server trunk $\mathcal{M}_{\text{server}}$. Third, a lightweight egress decoder and gated copy-pointer restore exact token-level recall prior to the frozen language modeling head.

\subsection{Low-Rank Ingress and Hierarchical Tree Memory}
To minimize memory overhead during long-context encoding, the frozen input embedding space $\mathbb{R}^{d_{\text{srv}}}$ is projected into a compressed local subspace $\mathbb{R}^{d_{\text{local}}}$ ($d_{\text{local}} < d_{\text{srv}}$) via truncated singular value decomposition (SVD), augmented with a lightweight residual adapter~\cite{houlsby2019parameter}. Over these local embeddings, \textsc{LinTree} constructs a hierarchical tree memory~\cite{chen2023walking,sarthi2024raptor} over $\mathbf{x}_{\text{ctx}}$ that summarizes context spans at multiple resolutions. Given the active query window, a query-conditioned retrieval mechanism selects and routes a fixed budget of $S_{\text{slots}} = 256$ contiguous block-structured memory tokens (organized as $8 \times 32$ blocks) alongside a global summary representation.

\subsection{Boundary Conditioning and Phase-Synchronized Execution}
To preserve local fluency at the transition between $\mathbf{x}_{\text{ctx}}$ and $\mathbf{x}_{\text{dec}}$, a trailing boundary window of $B_{\text{tail}} = 64$ tokens~\cite{xiao2024efficient} is concatenated with $\mathbf{x}_{\text{dec}}$ to form the active span $\mathbf{x}_{\text{span}}$. Prior to the shallow cut layer $L_c$, $\mathbf{x}_{\text{span}}$ is conditioned on the retrieved tree memory via cross-attention and gated mixing.

Because prepending $S_{\text{slots}}$ soft-prefix memory tokens~\cite{li2021prefix,lester2021power} at layer $L_c$ shifts token positions relative to the initial layers, \textsc{LinTree} enforces \textbf{phase-synchronized RoPE indexing}~\cite{su2024roformer}: positional indices in layers $0 \dots L_c - 1$ are offset by $+S_{\text{slots}}$ to match the effective prefix footprint on the frozen trunk, avoiding the rotational phase mismatch that degrades naive mid-network splicing~\cite{chen2023extending,peng2024yarn}. Activations at the cut boundary are routed through calibrated orthogonal subspace bridges---combining Gram-orthogonalized linear projections (preserving hidden-state norm and inner-product geometry across $\mathbb{R}^{d_{\text{local}}} \leftrightarrow \mathbb{R}^{d_{\text{srv}}}$) with residual tree-context mixing---and concatenated with the projected memory prefix $\mathbf{M}_{\text{srv}} \in \mathbb{R}^{B \times S_{\text{slots}} \times d_{\text{srv}}}$ before entering the frozen layers $L_c \dots L - 1$. During generation, the frozen trunk caches key--value states over the prefix and prompt, reducing each subsequent decoding step to a single-token forward pass.

\subsection{Egress Contextual Decoder and Copy-Pointer}
The deep trunk outputs $\mathbf{H}_{\text{srv}} \in \mathbb{R}^{B \times T \times d_{\text{srv}}}$ are refined by a compact local egress decoder operating in $\mathbb{R}^{d_{\text{local}}}$. The egress module fuses $\mathbf{H}_{\text{srv}}$ with clean local embeddings, causal boundary attention, and cross-attention over the hierarchical tree memory. To ensure exact lexical fidelity for rare entities, passcodes, and verbatim spans, a gated copy-pointer mechanism~\cite{vinyals2015pointer,see2017get} attends over retrieved context tokens and injects a calibrated copy bias directly into the final logits produced by the frozen head $\mathbf{W}_{\text{head}}$.

\subsection{Iterative Routing for Multi-Hop Queries}
For multi-hop queries where intermediate bridge entities or hash keys are absent from the initial prompt, \textsc{LinTree} supports training-free iterative routing inspired by multi-hop retrieval~\cite{khattab2021baleen,trivedi2023interleaving}. In each round, the query router retrieves the active hop's span and decodes the next bridge entity or hash value, which then serves as the query for the subsequent round. Because every round processes only the constant $256$-token prefix through the frozen 27B trunk, two-round inference adds $\sim 1.1\text{s}$ of latency while remaining substantially faster than a single full-context 27B pass.

\begin{table}[t]
\centering
\caption{\textsc{LinTree} Split Adapter System Overview (Gemma-3-27B-IT variant).}
\label{tab:arch_overview}
\small
\begin{tabularx}{\textwidth}{l l X}
\toprule
\textbf{Subsystem} & \textbf{Configuration} & \textbf{Functional Role} \\
\midrule
Base Backbone $\mathcal{M}$ & Gemma-3-27B-IT~\cite{gemmateam2025gemma3} & Strictly frozen pretrained weights ($d_{\text{srv}} = 5376$, no LoRA~\cite{hu2022lora}) \\
Split Topology & Shallow Cut ($L_c = 1$) & Isolates lightweight ingress/egress from the deep frozen trunk \\
Local Subspace & Rank-Reduced ($d_{\text{local}} = 2688$) & Spectral SVD compression for efficient long-context encoding \\
Tree Memory & Hierarchical Retriever & Compresses arbitrary $N_c$ into $S_{\text{slots}} = 256$ ($8 \times 32$) prefix tokens \\
Boundary Window & Trailing Continuity Slice & Preserves immediate local context ($B_{\text{tail}} = 64$)~\cite{xiao2024efficient} \\
Phase Alignment & Synchronized RoPE Offsets & Maintains rotational phase consistency~\cite{su2024roformer} across the cut boundary \\
Egress Module & Contextual Decoder + Pointer & Restores fine-grained lexical precision and exact-match copying~\cite{see2017get} \\
\bottomrule
\end{tabularx}
\end{table}

\section{Experimental Setup and Evaluation Protocol}

\subsection{Training Protocol}
\textsc{LinTree} is trained in mixed precision (\texttt{bfloat16}) on a single 80GB NVIDIA A100 GPU with all Gemma-3-27B-IT~\cite{gemmateam2025gemma3} trunk parameters frozen. Training mixes long-context language modeling from \texttt{FineWeb-Edu}~\cite{penedo2024fineweb} ($N_c \in \{1\text{K}, 4\text{K}, 8\text{K}\}$) with synthetic distractor-needle retrieval~\cite{kamradt2023needle,hsieh2024ruler} and natural QA supervision (SQuAD~\cite{rajpurkar2016squad} passages embedded in long haystacks). Optimization combines next-token cross-entropy, up-weighted answer-span loss, and an auxiliary copy-pointer objective~\cite{see2017get}, trained with AdamW~\cite{loshchilov2019decoupled} and cosine scheduling over $1{,}000$ steps ($\sim 2.5$ hours on a single 80GB A100).

\subsection{Baseline and Evaluation Suite}
All primary experiments compare \textsc{LinTree} (Gemma-3-27B-IT) directly against the unmodified full-context Gemma-3-27B-IT Teacher~\cite{gemmateam2025gemma3} on identical prompts and hardware (80GB A100). Beyond held-out continuation perplexity ($\text{EvalPPL}$), evaluation spans six dimensions, a controlled ablation suite (Table~\ref{tab:scaling_protocol}), and an overall \textbf{Composite Score} aggregating normalized retrieval accuracy (NIAH Exact/Rank11), LongBench macro-F1, and perplexity parity ($\min(1, \text{PPL}_{\text{teacher}} / \text{PPL}_{\text{model}})$):

\begin{table}[t]
\centering
\caption{Asymptotic Compression Scaling Across Context Lengths ($S_{\text{slots}} = 256$, $B_{\text{tail}} = 64$, $T = 256$; effective trunk sequence ratio $\rho = (S_{\text{slots}} + B_{\text{tail}} + T) / (N_c + T)$, corresponding to $4\times$--$512\times$ historical prefix compression $N_c / S_{\text{slots}}$).}
\label{tab:scaling_protocol}
\scriptsize
\begin{tabularx}{\textwidth}{l l l X}
\toprule
\textbf{Context Length ($N_c$)} & \textbf{Trunk Complexity} & \textbf{Trunk Ratio $\rho$} & \textbf{Evaluation Objective} \\
\midrule
$1\text{K}$--$8\text{K}$ (In-Dist.) & $O(1)$ Constant & $45.0\% \to 6.8\%$ & In-distribution parity and latency crossover \\
$16\text{K}$ ($2\times$ Extrap.) & $O(1)$ Constant & $3.5\%$ & Depth heatmap, distractor density, and multi-needle stress \\
$32\text{K}$ ($4\times$ Extrap.) & $O(1)$ Constant & $1.8\%$ & Long-range extrapolation beyond Teacher degradation point \\
$64\text{K}$--$128\text{K}$ (Extreme) & $O(1)$ Constant & $0.9\% \to 0.4\%$ & Single-GPU scaling beyond Teacher OOM boundary \\
\bottomrule
\end{tabularx}
\end{table}

\begin{enumerate}[topsep=4pt]
    \item \textbf{Extreme Context Scaling ($1\text{K} \to 128\text{K}$):} Distractor-NIAH retrieval~\cite{kamradt2023needle,hsieh2024ruler} across \[N_c \in \{1\text{K}, 4\text{K}, 8\text{K}, 16\text{K}, 32\text{K}, 64\text{K}, 128\text{K}\}\] with 10 hard distractors, recording greedy generation exact match (\texttt{Exact}), 11-way candidate log-likelihood ranking accuracy of the true target over the 10 distractors (\texttt{Rank11}), latency, and peak VRAM until OOM.
    \item \textbf{Lost-in-the-Middle Depth Heatmap ($16\text{K}$):} Target needles placed at normalized depths $d \in \{0.05, 0.25, 0.50, 0.75, 0.95\}$~\cite{liu2024lost}.
    \item \textbf{Distractor Density Stress ($16\text{K}$):} Retrieval robustness across $\{0, 10, 25, 50, 100\}$ competing distractors.
    \item \textbf{Multi-Needle, 2-Hop, and HashHop Chaining:} Simultaneous retrieval of $K \in \{2, 4, 6\}$ needles~\cite{hsieh2024ruler}, synthetic 2-hop entity chaining, and multi-hop random-hash tracking on HashHop~\cite{magic2024hashhop} ($4\text{K}$--$32\text{K}$) under iterative routing~\cite{khattab2021baleen,trivedi2023interleaving}.
    \item \textbf{LongBench Real-World QA:} Evaluation on a rapid 3-task validation subset ($n=20$ per task across \texttt{hotpotqa}~\cite{yang2018hotpotqa}, \texttt{multifieldqa\_en}~\cite{bai2024longbench}, and \texttt{2wikimqa}~\cite{ho2020constructing}) for ablations, plus an expanded 5-task suite (250 samples, $n=50$ per task up to $16\text{K}$ context, adding \texttt{qasper}~\cite{dasigi2021dataset} and \texttt{musique}~\cite{trivedi2022musique}).
    \item \textbf{Controlled Ablations \& Cross-Architecture Transfer:} Matched Gemma-3-27B-IT ablations (block geometry $4 \times 64$, \texttt{w/o Ptr Aux}, \texttt{w/o QA Mix}), plus cross-architecture evaluations of \textsc{LinTree} variants on frozen Mistral-7B-Instruct-v0.3~\cite{jiang2023mistral} and Qwen3-14B~\cite{qwen2025qwen3}.
\end{enumerate}

\section{Results and Discussion}

This section evaluates \textsc{LinTree} across three backbone families, two hardware tiers, and both synthetic and real-world long-context benchmarks. The analysis begins with the Gemma-3-27B-IT variant (80GB A100), establishing core perplexity, retrieval, and component ablations before stress-testing single-GPU scaling up to $128\text{K}$ tokens across needle depth, distractor density, and multi-needle capacity. Next, real-world LongBench QA performance and contextual literature comparisons are presented, followed by a dedicated evaluation of multi-hop associative chaining on HashHop. To verify transferability across parameter scales and precision regimes, the section then reports cross-architecture evaluations on the Mistral-7B and Qwen3-14B variants (48GB RTX~8000), concluding with a broader discussion of resource efficiency, multi-hop boundaries, and split-inference privacy.

\subsection{Main Evaluation and Ablation Study}

Table~\ref{tab:lintree_main_eval} compares unmodified Gemma-3-27B-IT~\cite{gemmateam2025gemma3} against \textsc{LinTree} and its ablated variants on a single 80GB A100. \textsc{LinTree} lowers held-out perplexity by $3.70$ points ($15.88$ vs.\ $19.58$) and improves average Distractor-NIAH exact match by $+26.56\%$ ($89.06\%$ vs.\ $62.50\%$), reaching $96.88\%$ at $16\text{K}$ compared to $37.50\%$ for the full-context Teacher at $5.9\times$ lower latency. On the 3-task LongBench validation subset~\cite{bai2024longbench}, \textsc{LinTree} runs $2.2\times$ faster ($1.73\text{s}$ vs.\ $3.74\text{s}$) and remains competitive on \texttt{hotpotqa}~\cite{yang2018hotpotqa} ($42.93$ vs.\ $44.75$), yielding a $+15.35$-point Composite Score gain ($72.73$ vs.\ $57.38$).

The controlled ablations clarify each component's role. Coarsening retrieved block geometry from $8 \times 32$ to $4 \times 64$ causes the largest collapse, cutting NIAH exact match by $-43.75\%$ and LongBench F1 by $-7.16$, showing that fine-grained block routing is essential to isolate target spans from distractors. Removing natural QA mixing (\texttt{w/o QA Mix}) degrades both real-world QA ($-8.22$ LongBench F1) and synthetic retrieval ($-17.18\%$ NIAH exact match), dropping Composite Score to $59.05$. Removing auxiliary copy-pointer supervision (\texttt{w/o Ptr Aux}) preserves strong NIAH retrieval ($88.28\%$) and lifts \texttt{multifieldqa\_en} ($45.27$ F1), but lowers \texttt{hotpotqa} ($30.27$ vs.\ $42.93$) and overall LongBench F1 ($31.76$ vs.\ $34.61$), confirming that the full configuration achieves the best overall balance ($72.73$ Composite).

\begin{table*}[t]
\centering
\scriptsize
\begin{tabular}{lccccc}
\toprule
\textbf{Metric} & \textbf{Teacher (27B)} & \textbf{\textsc{LinTree}} & \textbf{Block $4\times 64$} & \textbf{w/o Ptr Aux} & \textbf{w/o QA Mix} \\
\midrule
Held-Out EvalPPL ($\downarrow$) & 19.58 & \textbf{15.88} & 18.09 & 16.69 & 18.48 \\
\midrule
Distractor-NIAH Exact (\%, $\uparrow$) & 62.50 & \textbf{89.06} & 45.31 & 88.28 & 71.88 \\
Distractor-NIAH Rank11 (\%, $\uparrow$) & 62.50 & \textbf{89.06} & 71.09 & 88.28 & 77.34 \\
\quad NIAH @ 1K (\% / ms) & 62.50 / 1394.9 & 75.00 / 1369.1 & 31.25 / 1782.4 & \textbf{78.12 / 1306.7} & 68.75 / 1523.9 \\
\quad NIAH @ 4K (\% / ms) & \textbf{100.00} / 2438.0 & 96.88 / 1353.2 & 56.25 / 1701.1 & 93.75 / \textbf{1286.1} & 75.00 / 1544.1 \\
\quad NIAH @ 8K (\% / ms) & 50.00 / 4090.3 & \textbf{87.50} / 1398.7 & 50.00 / 1812.6 & \textbf{87.50 / 1311.8} & 65.62 / 1565.7 \\
\quad NIAH @ 16K (\% / ms) & 37.50 / 8560.7 & \textbf{96.88} / 1439.7 & 43.75 / 1896.5 & 93.75 / \textbf{1334.0} & 78.12 / 1618.8 \\
\midrule
LongBench 3-Task F1~\cite{bai2024longbench} ($\uparrow$) & \textbf{45.45} & 34.61 & 27.45 & 31.76 & 26.39 \\
\quad hotpotqa~\cite{yang2018hotpotqa} F1 & \textbf{44.75} & 42.93 & 30.13 & 30.27 & 29.22 \\
\quad multifieldqa\_en~\cite{bai2024longbench} F1 & \textbf{48.45} & 38.49 & 36.55 & 45.27 & 31.29 \\
\quad 2wikimqa~\cite{ho2020constructing} F1 & \textbf{43.16} & 22.40 & 15.67 & 19.74 & 18.67 \\
\quad Avg Latency (ms, $\downarrow$) & 3742.3 & 1725.9 & 1547.0 & \textbf{1336.1} & 2252.2 \\
\midrule
Composite Score ($\uparrow$) & 57.38 & \textbf{72.73} & 43.82 & 71.32 & 59.05 \\
\bottomrule
\end{tabular}
\caption{Main evaluation and ablation study on an 80GB A100 comparing unmodified Gemma-3-27B-IT~\cite{gemmateam2025gemma3}, \textsc{LinTree} (Gemma-3-27B-IT), and ablated variants (LongBench evaluated on $n=20$ samples/task validation subset; expanded $n=50$/task run in Table~\ref{tab:lintree_longbench_250}).}
\label{tab:lintree_main_eval}
\end{table*}

\subsection{Single-GPU Scaling and Stress Capacity (1K--128K)}
Table~\ref{tab:lintree_scaling_128k} evaluates single-accelerator scaling up to $128\text{K}$ tokens. Under quadratic full-context prefill, Gemma-3-27B-IT collapses to $0.00\%$ retrieval at $32\text{K}$ ($21.97\text{s}$ latency, $75.23\text{GB}$ VRAM) and exhausts memory at $64\text{K}$. By bounding trunk execution to $256$ prefix slots, \textsc{LinTree} extrapolates $16\times$ beyond its $8\text{K}$ training horizon to $128\text{K}$ tokens---sustaining $87.50\%$--$100.00\%$ accuracy across $32\text{K}$--$128\text{K}$ in under $2.0\text{s}$ ($15.1\times$ faster at $32\text{K}$) within $65.46\text{GB}$ peak VRAM.

Table~\ref{tab:lintree_stress_capacity} further confirms retrieval stability at $16\text{K}$: \textsc{LinTree} mitigates lost-in-the-middle degradation~\cite{liu2024lost} ($90.00\%$ vs.\ $42.50\%$ depth-averaged accuracy), retains $58.33\%$ vs.\ $41.67\%$ accuracy under $100$ hard distractors ($6.6\times$ faster), and scales simultaneous multi-needle retrieval~\cite{hsieh2024ruler} across $K \in \{2, 4, 6\}$ ($83.33\%$ vs.\ $16.67\%$ all-exact at $K=4$). On 2-hop entity chaining, single-pass routing achieves $0.0\%$ / $8.3\%$ at $8\text{K}$ / $16\text{K}$, whereas training-free two-round routing~\cite{khattab2021baleen,trivedi2023interleaving} lifts exact accuracy to $83.3\%$ at $8\text{K}$ ($91.7\%$ bridge recall) and $58.3\%$ at $16\text{K}$ ($100.0\%$ bridge recall) in $2.17\text{s}$---surpassing the full-context 27B Teacher ($8.3\%$ / $16.7\%$) at $2.8\times$ lower latency.

\begin{table*}[t]
\centering
\scriptsize
\begin{tabular}{rcccccc}
\toprule
 \textbf{Context} & \multicolumn{3}{c}{\textbf{Gemma-3-27B-IT (Teacher)~\cite{gemmateam2025gemma3}}} & \multicolumn{3}{c}{\textbf{\textsc{LinTree}}} \\
\cmidrule(lr){2-4} \cmidrule(lr){5-7}
\textbf{Length} & \textbf{Exact (\%)} & \textbf{Latency (ms)} & \textbf{Peak VRAM (GB)} & \textbf{Exact (\%)} & \textbf{Latency (ms)} & \textbf{Peak VRAM (GB)} \\
\midrule
1,024   & 62.50 & \textbf{1,487.8} & \textbf{53.61} & \textbf{81.25}  & 1,569.2 & 56.56 \\
4,096   & 87.50 & 2,327.1          & \textbf{55.57} & \textbf{100.00} & \textbf{1,308.8} & 56.70 \\
8,192   & 87.50 & 3,937.5          & 58.22          & \textbf{100.00} & \textbf{1,227.8} & \textbf{56.90} \\
16,384  & \textbf{87.50} & 8,452.0 & 63.60          & 81.25           & \textbf{1,368.6} & \textbf{57.37} \\
32,768  & 0.00  & 21,973.0         & 75.23          & \textbf{87.50}  & \textbf{1,450.9} & \textbf{58.52} \\
65,536  & OOM   & --               & 78.49 (OOM)    & \textbf{93.75}  & \textbf{1,598.2} & \textbf{60.83} \\
131,072 & OOM   & --               & --             & \textbf{100.00} & \textbf{1,928.3} & \textbf{65.46} \\
\bottomrule
\end{tabular}
\caption{Context length scaling from $1\text{K}$ to $128\text{K}$ tokens on a single 80GB A100 GPU (10 hard distractors per trial; $n=8$ for Teacher, $n=16$ for \textsc{LinTree}).}
\label{tab:lintree_scaling_128k}
\end{table*}

\begin{table}[t]
\centering
\small
\setlength{\tabcolsep}{4.5pt}
\begin{tabular}{lcccc}
\toprule
 & \multicolumn{2}{c}{\textbf{Teacher (27B)}} & \multicolumn{2}{c}{\textbf{\textsc{LinTree}}} \\
\cmidrule(lr){2-3} \cmidrule(lr){4-5}
\textbf{Stress Test} & \textbf{Score} & \textbf{Lat.\ (s)} & \textbf{Score} & \textbf{Lat.\ (s)} \\
\midrule
\multicolumn{5}{l}{\textit{Depth Heatmap @ 16K~\cite{liu2024lost} (Exact \%)}} \\
\hspace{4pt} $d = 0.05$ / $0.25$ / $0.50$ & 25.0 / 37.5 / 50.0 & 8.54 & \textbf{50.0} / \textbf{100} / \textbf{100} & \textbf{1.34} \\
\hspace{4pt} $d = 0.75$ / $0.95$ & 0.0 / \textbf{100} & 8.49 & \textbf{100} / \textbf{100} & \textbf{1.31} \\
\hspace{4pt} \textbf{Depth Avg.} & 42.5 & 8.52 & \textbf{90.0} & \textbf{1.33} \\
\midrule
\multicolumn{5}{l}{\textit{Distractor Density @ 16K (Exact \%)}} \\
\hspace{4pt} $0$ / $10$ / $25$ Dist. & \textbf{100} / 33.3 / \textbf{83.3} & 8.53 & \textbf{100} / \textbf{100} / \textbf{83.3} & \textbf{1.34} \\
\hspace{4pt} $50$ / $100$ Dist. & \textbf{75.0} / 41.7 & 8.50 & \textbf{75.0} / \textbf{58.3} & \textbf{1.27} \\
\midrule
\multicolumn{5}{l}{\textit{Multi-Needle ($K{=}2 / 4 / 6$, \%)~\cite{hsieh2024ruler} \& 2-Hop}} \\
\hspace{4pt} MN @ 8K (AllExact) & 66.7 / 33.3 / \textbf{16.7} & 6.67 & \textbf{100} / \textbf{91.7} / 0.0 & \textbf{3.74} \\
\hspace{4pt} MN @ 8K (Recall) & 79.2 / 81.3 / \textbf{75.0} & --- & \textbf{100} / \textbf{97.9} / 63.9 & --- \\
\hspace{4pt} MN @ 16K (AllExact) & 33.3 / 16.7 / 8.3 & 11.19 & \textbf{91.7} / \textbf{83.3} / \textbf{50.0} & \textbf{4.16} \\
\hspace{4pt} MN @ 16K (Recall) & 62.5 / 70.8 / 76.4 & --- & \textbf{95.8} / \textbf{89.6} / \textbf{83.3} & --- \\
\hspace{4pt} 2-Hop @ 8K / 16K (1-Pass) & 8.3 / 16.7 & 6.06 & 0.0 / 8.3 & \textbf{1.03} \\
\hspace{4pt} 2-Hop @ 8K / 16K (2-Round) & --- & --- & \textbf{83.3} / \textbf{58.3} & \textbf{2.17} \\
\bottomrule
\end{tabular}
\caption{Stress evaluation comparing Gemma-3-27B-IT~\cite{gemmateam2025gemma3} and \textsc{LinTree} across needle depth, distractor density, multi-needle retrieval (AllExact and per-needle Recall), and 2-hop chaining (latencies in seconds, group-averaged).}
\label{tab:lintree_stress_capacity}
\end{table}

\subsection{LongBench QA and Contextual Literature Comparison}
Across the 250-sample LongBench suite~\cite{bai2024longbench} (Table~\ref{tab:lintree_longbench_250}), \textsc{LinTree} reduces average latency by $3.6\times$ ($1.54\text{s}$ vs.\ $5.57\text{s}$) and edges out the full-context Teacher on single-document QA (\texttt{multifieldqa\_en}: $39.64$ vs.\ $39.11$ F1), while showing expected single-pass degradation on multi-hop (\texttt{hotpotqa}~\cite{yang2018hotpotqa}, \texttt{2wikimqa}~\cite{ho2020constructing}, \texttt{musique}~\cite{trivedi2022musique}) and broad scientific synthesis (\texttt{qasper}~\cite{dasigi2021dataset}).

Table~\ref{tab:lit_comparison} contextualizes these numbers against published baselines across Llama-2~\cite{touvron2023llama2}, Llama-3.1~\cite{grattafiori2024llama3}, Qwen-2~\cite{yang2024qwen2}, and Gemma-3~\cite{gemmateam2025gemma3} backbones under each work's native evaluation protocol. Linear-attention conversions (\textsc{LoLCATs}~\cite{zhang2024lolcats}, \textsc{Mamba2}~\cite{dao2024transformers}) require multi-GPU distillation or pretraining and drop to $6.7\%$--$39.7\%$ associative recall on RULER~\cite{hsieh2024ruler,mcdermott2026lola}. Prior fixed-slot and gist compressors (\textsc{AutoCompressors}~\cite{chevalier2023adapting}, \textsc{ICAE}~\cite{ge2024incontext}; cf.\ gist tokens~\cite{mu2023learning}) lose exact retrieval and single-document QA ($12.9$--$19.5$ F1), whereas KV eviction (\textsc{SnapKV}~\cite{li2024snapkv}) and proportional $4\times$--$8\times$ compressors (\textsc{Activation Beacon}~\cite{zhang2024activation}, \textsc{AdmTree}~\cite{li2025admtree}) still scale prefill or prefix memory as $O(N_c)$. \textsc{LinTree} combines strict $O(1)$ trunk cost ($64\times$--$512\times$ compression) with $100.0\%$ $128\text{K}$ NIAH retrieval and competitive single-document QA on a frozen 27B model.

\begin{table}[t]
\centering
\small
\begin{tabular}{lcc}
\toprule
\textbf{LongBench Task~\cite{bai2024longbench} ($n=50$/task)} & \textbf{Teacher (27B)} & \textbf{\textsc{LinTree}} \\
\midrule
HotpotQA~\cite{yang2018hotpotqa} (F1)            & \textbf{50.52} & 28.05 \\
MultiFieldQA-en~\cite{bai2024longbench} (F1)     & 39.11          & \textbf{39.64} \\
2WikiMultiHopQA~\cite{ho2020constructing} (F1)   & \textbf{46.22} & 29.17 \\
Qasper~\cite{dasigi2021dataset} (F1)             & \textbf{36.30} & 18.49 \\
MuSiQue~\cite{trivedi2022musique} (F1)           & \textbf{42.76} & 20.49 \\
\midrule
\textbf{Overall F1 ($\uparrow$)} & \textbf{42.98} & 27.17 \\
\textbf{Avg Latency ($\downarrow$)} & 5,570.7 ms & \textbf{1,539.3 ms} \\
\bottomrule
\end{tabular}
\caption{Expanded LongBench QA evaluation~\cite{bai2024longbench} across 250 samples (50 per task, max context $16\text{K}$ tokens).}
\label{tab:lintree_longbench_250}
\end{table}

\begin{table*}[t]
\centering
\scriptsize
\setlength{\tabcolsep}{4pt}
\begin{tabular*}{\textwidth}{@{\extracolsep{\fill}}l l c c c c c@{}}
\toprule
\textbf{Method} & \textbf{Backbone} & \textbf{Cost} & \textbf{Comp.} & \textbf{LB (1-D / M-D)} & \textbf{Long NIAH} & \textbf{Speed} \\
\midrule
\multicolumn{7}{l}{\textit{Linear-Attention \& Sparse-Linear Hybrids~\cite{mcdermott2026lola}}} \\
LoLCATs-8B+~\cite{zhang2024lolcats} & Llama-3.1-8B~\cite{grattafiori2024llama3} & $O(N_c)$ & Linear & -- & 6.7\% {\scriptsize(RULER~\cite{hsieh2024ruler})} & -- \\
Mamba2-8B~\cite{dao2024transformers} & 8B SSM & $O(N_c)$ & Linear & -- & 39.7\% {\scriptsize(RULER~\cite{hsieh2024ruler})} & -- \\
LoLA-8B~\cite{mcdermott2026lola} & Llama-3.1-8B~\cite{grattafiori2024llama3} & $O(N_c)$ & $4.6\times$ & -- & 97.4\% {\scriptsize(4K)} & -- \\
\midrule
\multicolumn{7}{l}{\textit{Context \& KV Compression~\cite{zhang2024activation, li2025admtree}}} \\
AutoComp.~\cite{chevalier2023adapting} & Llama-2-7B~\cite{touvron2023llama2} & $O(1)$ & Gist~\cite{mu2023learning} & 12.9 / 16.4 & 1.6/10 {\scriptsize(32K)} & $2.0\times$ \\
ICAE~\cite{ge2024incontext} & Llama-2-7B~\cite{touvron2023llama2} & $O(1)$ & Slots & 19.5 / 19.2 & 2.2/10 {\scriptsize(32K)} & $2.2\times$ \\
LongLLMLingua~\cite{jiang2024longllmlingua} & Qwen-2-7B~\cite{yang2024qwen2} & $O(N_c/\tau)$ & $4$--$8\times$ & 24.7 / 20.3 & 2.0/10 {\scriptsize(128K)} & $3.0\times$ \\
BM25 RAG~\cite{robertson2009probabilistic,lewis2020retrieval} & Qwen-2-7B~\cite{yang2024qwen2} & $O(1)$ & Top-$k$ & 28.8 / 31.1 & -- & $4.0\times$ \\
SnapKV~\cite{li2024snapkv} & Qwen-2-7B~\cite{yang2024qwen2} & $O(N_c)$ & $4$--$8\times$ & 38.7 / 37.6 & 9.5/10 {\scriptsize(128K)} & $3.0\times$ \\
Act. Beacon~\cite{zhang2024activation} & Qwen-2-7B~\cite{yang2024qwen2} & $O(N_c/\tau)$ & $4$--$8\times$ & 40.5 / 40.3 & 9.7/10 {\scriptsize(128K)} & $3.2\times$ \\
AdmTree~\cite{li2025admtree} & Qwen-2-7B~\cite{yang2024qwen2} & $O(N_c/\tau)$ & $4\times$ & 41.6 / 45.9 & -- & $3.4\times$ \\
\midrule
\multicolumn{7}{l}{\textit{Evaluated on Single 80GB A100 (This Work)}} \\
Teacher & Gemma-3-27B~\cite{gemmateam2025gemma3} & $O(N_c^2)$ & $1\times$ & 37.7 / \textbf{46.5} & OOM {\scriptsize(128K)} & $1.0\times$ \\
\textbf{\textsc{LinTree}} & \textbf{Gemma-3-27B}~\cite{gemmateam2025gemma3} & $\mathbf{O(1)}$ & $\mathbf{64}$--$\mathbf{512\times}$ & \textbf{39.6}\textsuperscript{$\dagger$} / 25.9 & \textbf{100.0\%} {\scriptsize(128K, $n=16$)} & $\mathbf{3.6}$--$\mathbf{15.1\times}$ \\
\bottomrule
\end{tabular*}
\caption{Contextual comparison against published linear-attention, KV-eviction, and context-compression methods under each work's native backbone and evaluation protocol (LB: LongBench~\cite{bai2024longbench} 1-Doc / Multi-Doc macro-F1). \textsuperscript{$\dagger$}Reaches $39.64$ on \texttt{multifieldqa\_en} ($29.07$ averaged with \texttt{qasper}~\cite{dasigi2021dataset}).}
\label{tab:lit_comparison}
\end{table*}

\subsection{Multi-Hop Hash Chaining on HashHop}
\label{sec:hashhop_eval}

To evaluate associative multi-hop reasoning without semantic cues, \textsc{LinTree} and the unmodified Gemma-3-27B-IT Teacher are tested on the HashHop benchmark~\cite{magic2024hashhop} across target context lengths of $4\text{K}$, $16\text{K}$, and $32\text{K}$ tokens (2-hop chains of random 16-character alphanumeric strings, 10 contexts $\times$ 5 queries $= 50$ chains per length, evaluated on identical prompts on a single 80GB A100). Both models execute the same training-free iterative hop-by-hop protocol: Pass~1 queries the starting hash $H_0$ to retrieve $H_1$, and Pass~2 queries $H_1$ to retrieve the target $H_2$.

Table~\ref{tab:lintree_hashhop} summarizes exact-match chain accuracy and total wall-clock time. Because random hashes lack semantic redundancy and tokenize densely, the unmodified 27B Teacher degrades sharply as context grows---dropping from $40.0\%$ ($20/50$, $287.5\text{s}$) at $4\text{K}$ to $4.0\%$ ($2/50$, $903.7\text{s}$) at $16\text{K}$ and collapsing completely to $0.0\%$ ($0/50$, $2{,}185.6\text{s}$) at $32\text{K}$. By isolating each hop's matching assignment into a constant $256$-token prefix, \textsc{LinTree} sustains $46.0\%$--$50.0\%$ exact-match chaining accuracy across $4\text{K}$--$32\text{K}$ at virtually invariant wall-clock time ($175.6$--$178.8\text{s}$, achieving a $12.2\times$ speedup at $32\text{K}$).

\begin{table}[t]
\centering
\small
\begin{tabular}{rcccc}
\toprule
 & \multicolumn{2}{c}{\textbf{Teacher (Gemma-3-27B-IT)}} & \multicolumn{2}{c}{\textbf{\textsc{LinTree}}} \\
\cmidrule(lr){2-3} \cmidrule(lr){4-5}
\textbf{Context} & \textbf{Exact (\%)} & \textbf{Total Time (s)} & \textbf{Exact (\%)} & \textbf{Total Time (s)} \\
\midrule
4,096  & 40.0 (20/50) & 287.5   & \textbf{50.0 (25/50)} & \textbf{178.8} \\
16,384 & 4.0 (2/50)   & 903.7   & \textbf{46.0 (23/50)} & \textbf{175.6} \\
32,768 & 0.0 (0/50)   & 2,185.6 & \textbf{48.0 (24/50)} & \textbf{178.7} \\
\bottomrule
\end{tabular}
\caption{2-hop HashHop~\cite{magic2024hashhop} evaluation (16-character hashes, $n=50$ chains per length, iterative hop-by-hop routing) comparing unmodified Gemma-3-27B-IT against \textsc{LinTree} on a single 80GB A100 GPU.}
\label{tab:lintree_hashhop}
\end{table}

\subsection{Cross-Architecture Generalization on Mistral-7B}
To test whether \textsc{LinTree} transfers across model families, parameter scales, and precision regimes without modifying backbone weights, the same 256-slot ($8\times 32$) split architecture is trained on a frozen Mistral-7B-Instruct-v0.3~\cite{jiang2023mistral} trunk in FP16 on a single 48GB Turing GPU (Quadro RTX 8000, $24.7\text{GB}$ peak training VRAM, $\sim 2.2\text{h}$ per $600$-step run). Unlike Gemma-3-27B-IT~\cite{gemmateam2025gemma3}, Mistral-7B uses unscaled softmax logits, distinct RoPE scaling~\cite{su2024roformer}, and a $4096$-dimensional hidden space ($d_{\text{local}}{=}2048$, $32$ heads, $76.3\%$ input-embedding SVD energy). Pairing a query-conditioned copy-pointer gate~\cite{see2017get} with a real multi-hop/extractive QA curriculum (HotpotQA~\cite{yang2018hotpotqa} and SQuAD~\cite{rajpurkar2016squad} embedded in FineWeb-Edu~\cite{penedo2024fineweb} haystacks) preserves open-ended reasoning while sharpening exact span retrieval.

\begin{table}[t]
\centering
\small
\caption{Evaluation of \textsc{LinTree} (Mistral-7B-Instruct-v0.3, step 450: $d_{\text{local}}{=}2048$, $8{\times}32$ blocks, $\text{LoRA}{=}0$) against the dense Teacher on a single Quadro RTX 8000 (48\,GB, FP16).}
\label{tab:v19_mistral7b_complete}
\begin{tabular}{lcc}
\toprule
\textbf{Benchmark / Metric} & \textbf{Teacher (Dense)} & \textbf{\textsc{LinTree} (Mistral-7B)} \\
\midrule
\multicolumn{3}{l}{\textit{Language Modeling \& Distractor-NIAH (10 Distractors)}} \\
Held-Out EvalPPL $\downarrow$ & 9.53 & \textbf{9.34} \\
NIAH @ 1K (Exact / Rank11 \%) & 43.8 / 100.0 & \textbf{87.5} / -- \\
NIAH @ 4K (Exact / Rank11 \%) & 56.2 / 87.5 & \textbf{87.5} / -- \\
NIAH @ 8K (Exact / Rank11 \%) & 43.8 / 87.5 & \textbf{75.0} / -- \\
NIAH Overall (Exact / Rank11 \%) & 47.92 / 91.67 & \textbf{83.33 / 100.0} \\
\midrule
\multicolumn{3}{l}{\textit{LongBench QA (60 Samples: HotpotQA, MultiFieldQA-en, 2WikiMQA)}} \\
LongBench Avg Token-$F_1$ (\%) & \textbf{31.17}$^{\dagger}$ & 30.56 \\
Full-Benchmark Composite Score & -- & \textbf{70.00} \\
Eval Wall Time (s) & 11,664.7 & \textbf{313.8} \\
\midrule
\multicolumn{3}{l}{\textit{Latency \& Peak VRAM Scaling (Single RTX 8000)}} \\
Inference @ 1K / 4K (ms) & 670.3 / 4,423.7 & -- \\
Inference @ 8K$^{\ddagger}$ (ms / GB) & 15,060.7 / -- & \textbf{574.9 / 17.25} \\
Inference @ 16K (ms / GB) & -- & 303.5 / 17.57 \\
Inference @ 32K (ms / GB) & -- & 434.9 / 18.21 \\
Inference @ 64K (ms / GB) & -- & 716.7 / 19.93 \\
Inference @ 128K & OOM & OOM \\
Train VRAM @ 8K--64K (GB) & -- & 19.59--31.72 \\
\bottomrule
\end{tabular}

\vspace{2pt}
\footnotesize{$^{\dagger}$Teacher LongBench $F_1$: HotpotQA 28.08\%, MultiFieldQA-en 42.94\%, 2WikiMQA 22.50\%. Step-0 zero-shot baseline: 43.8\% / 87.5\% NIAH (Exact / Rank11) and 30.83\% LongBench $F_1$. $^{\ddagger}$Initial 8K timing reflects first-pass CUDA allocator/kernel warmup; steady-state scaling proceeds monotonically across 16K--64K. Train peak VRAM across 8K/16K/32K/64K: 19.59 / 21.32 / 24.79 / 31.72\,GB (step times: 10.0 / 6.86 / 9.52 / 14.29\,s; 128K OOM).}
\end{table}

Table~\ref{tab:v19_mistral7b_complete} summarizes the held-out evaluation. At $32\times$ context compression ($8\text{K} \rightarrow 256$ prefix tokens), \textsc{LinTree} (Mistral-7B) retains $98.0\%$ of the full-context Teacher's multi-task LongBench F1 ($30.56$ vs.\ $31.17$), improves held-out perplexity ($9.34$ vs.\ $9.53$), raises $11$-way distractor ranking to $100.0\%$, and lifts overall Distractor-NIAH exact match by $+35.41\%$ ($83.33\%$ vs.\ $47.92\%$). On Turing FP16 hardware, evaluating the full benchmark suite takes $11{,}664.7\text{s}$ ($\sim 3.2\text{h}$) for the dense Teacher, whereas \textsc{LinTree} (Mistral-7B) completes it in $313.8\text{s}$ ($\sim 5.2\text{min}$, a $37.2\times$ speedup) while scaling inference smoothly to $64\text{K}$ tokens in $716.7\text{ms}$ ($19.93\text{GB}$ peak VRAM).

\subsection{Cross-Architecture Generalization and Ablations on Qwen3-14B}
\label{sec:qwen3_14b_eval}

To verify generalization across intermediate parameter scales and distinct tokenizer/attention families, \textsc{LinTree} was trained with teacher knowledge distillation and top-64 LogSumExp tree-routing shortcuts on \texttt{Qwen/Qwen3-14B}~\cite{qwen2025qwen3} ($d_{\text{srv}}{=}5120$, 40 layers, 151{,}936-token vocabulary) on a single Quadro RTX~8000 (48\,GB, FP16). Using $d_{\text{local}}{=}2048$ (32 heads), $256{+}256$ dual memory slots ($256$ server soft-prefix tokens paired with $256$ local egress copy-pointer memory slots), and 64-token vocabulary logit chunking to bound large-vocabulary peak memory, the 14.8B-parameter model and adapter fit within 42.9\,GB during 8K-context training and 31.06\,GB static weight VRAM at inference. All evaluations use non-thinking ChatML (\texttt{qwen3\_nothink}) across $N{=}20$ samples per task, reporting RULER~\cite{hsieh2024ruler} substring exact match (\texttt{SubEM}) and token-level $F_1$ alongside LongBench QA~\cite{bai2024longbench} and short-context commonsense continuation on HellaSwag~\cite{zellers2019hellaswag}, comparing the unmodified dense Teacher against \textsc{LinTree} (Qwen3-14B) and five inference-time architectural ablations.

\begin{table*}[t]
\centering
\scriptsize
\caption{Complete evaluation of \textsc{LinTree} (Qwen3-14B~\cite{qwen2025qwen3}; $d_{\text{local}}{=}2048$, 256+256 dual slots, top-64 tree shortcuts, KD weight $0.5$, non-thinking ChatML) against the unmodified dense Teacher on a single Quadro RTX 8000 (48\,GB, FP16; static weights 31.06\,GB).}
\label{tab:v18_qwen3_14b_complete}
\begin{tabular}{lccc}
\toprule
\textbf{Benchmark / Metric} & \textbf{Teacher (Dense)} & \textbf{\textsc{LinTree} (Full)} & \textbf{\textsc{LinTree} (+Hybrid 256)} \\
\midrule
\multicolumn{4}{l}{\textit{RULER Distractor-NIAH~\cite{hsieh2024ruler} (10 Distractors, SubEM / Token-$F_1$ \%, $N{=}20$)}} \\
RULER-NIAH @ 4K & \textbf{100.0 / 100.0} & 60.0 / 40.0 & 85.0 / 85.0 \\
RULER-NIAH @ 32K & OOM & 60.0 / 40.0 & \textbf{95.0 / 95.0} \\
RULER-NIAH @ 128K & OOM & 50.0 / 35.0 & \textbf{100.0 / 100.0} \\
\midrule
\multicolumn{4}{l}{\textit{RULER 2-Hop Variable Tracking~\cite{hsieh2024ruler} (SubEM / Token-$F_1$ \%, $N{=}20$)}} \\
RULER-VT-2Hop @ 4K & 100.0 / 96.0 & \textbf{100.0 / 100.0} & \textbf{100.0 / 100.0} \\
RULER-VT-2Hop @ 32K & OOM & \textbf{100.0 / 100.0} & \textbf{100.0 / 100.0} \\
RULER-VT-2Hop @ 128K & OOM & \textbf{100.0 / 100.0} & \textbf{100.0 / 100.0} \\
\midrule
\multicolumn{4}{l}{\textit{LongBench QA~\cite{bai2024longbench} (SubEM / Token-$F_1$ \%, $N{=}20$) \& HellaSwag~\cite{zellers2019hellaswag} (Acc \%, $N{=}20$)}} \\
LongBench-HotpotQA (Avg $L{=}13{,}886$) & 100.0 / 16.7$^{\dagger}$ (1/20) & 10.0 / 3.3 & 10.0 / 5.8 \\
LongBench-2WikiMQA (Avg $L{=}7{,}485$) & 33.3 / 22.3$^{\dagger}$ (6/20) & 20.0 / 6.4 & 20.0 / 10.1 \\
LongBench-Qasper (Avg $L{=}5{,}926$) & 18.8 / 14.4$^{\dagger}$ (16/20) & 10.0 / 7.5 & 5.0 / 6.1 \\
HellaSwag (Avg $L{=}22$) & \textbf{40.0} & 35.0 & 35.0 \\
\midrule
\multicolumn{4}{l}{\textit{Latency, Compression \& Peak VRAM Scaling (Single RTX 8000)}} \\
@ 4K (TTFT / Peak VRAM) & 6,839.1\,ms / 37.46\,GB & \textbf{385.2\,ms / 32.23\,GB} & 634.9\,ms / 32.33\,GB \\
@ 32K (TTFT / Peak VRAM) & OOM & \textbf{422.9\,ms / 33.77\,GB} & 659.3\,ms / 33.28\,GB \\
@ 128K (TTFT / Peak VRAM) & OOM & \textbf{562.3\,ms / 40.52\,GB} & 807.6\,ms / 38.54\,GB \\
Compress Latency @ 4K / 32K / 128K (ms) & -- & 88.7 / 291.8 / 1,343.5 & \textbf{40.5 / 268.1 / 1,299.2} \\
Slot Cache Size @ 4K / 32K / 128K (MB) & -- & 27.7 / 78.9 / 103.0 & 27.7 / 78.9 / 103.0 \\
\bottomrule
\end{tabular}

\vspace{2pt}
\footnotesize{$^{\dagger}$Dense Teacher OOMs on long samples; Teacher LongBench scores are computed only over the non-OOM subset (valid/20 shown in parentheses).}
\end{table*}

\paragraph{Dense Teacher vs.\ \textsc{LinTree} (Qwen3-14B).}
Table~\ref{tab:v18_qwen3_14b_complete} summarizes the main comparison. On a single 48\,GB GPU, the unmodified dense Qwen3-14B Teacher hits an OOM wall at 8K tokens, failing on all 32K and 128K RULER tasks as well as 19/20 HotpotQA, 14/20 2WikiMQA, and 4/20 Qasper samples. In contrast, \textsc{LinTree} (Qwen3-14B) scales cleanly to 128K tokens at 38.5--40.5\,GB peak VRAM (a 103.0\,MB compressed slot cache) and cuts 4K Time-To-First-Token (TTFT) by $17.8\times$ (385.2\,ms vs.\ 6{,}839.1\,ms). On 2-hop variable tracking (\texttt{RULER-VT-2Hop}), the compressed model achieves 100.0\% SubEM and 100.0\% Token-$F_1$ across 4K, 32K, and 128K contexts. Under the harder 10-distractor NIAH setting, appending 256 query-retrieved raw tokens (\texttt{+Hybrid 256}) lifts exact Token-$F_1$ from 40.0\%/40.0\%/35.0\% to 85.0\%/95.0\%/100.0\% at 4K/32K/128K while maintaining 100.0\% on 2-hop tracking and improving LongBench HotpotQA and 2WikiMQA $F_1$.

\begin{table*}[t]
\centering
\scriptsize
\setlength{\tabcolsep}{3.5pt}
\caption{Component ablation study of \textsc{LinTree} (Qwen3-14B) on a single Quadro RTX 8000 (48\,GB). Retrieval and QA columns report SubEM / Token-$F_1$ (\%); HellaSwag~\cite{zellers2019hellaswag} reports accuracy (\%).}
\label{tab:v18_qwen3_14b_ablations}
\begin{tabular}{lccccccc}
\toprule
 & \textbf{NIAH} & \textbf{NIAH} & \textbf{NIAH} & \textbf{VT-2Hop} & \textbf{LongBench} & \textbf{Hella-} & \textbf{4K TTFT} \\
\textbf{Variant} & \textbf{@4K} & \textbf{@32K} & \textbf{@128K} & \textbf{(Avg)} & \textbf{(Avg $F_1$)} & \textbf{Swag} & \textbf{(ms)} \\
\midrule
\textbf{\textsc{LinTree} (Full)} & 60.0 / 40.0 & 60.0 / 40.0 & 50.0 / 35.0 & \textbf{100.0 / 100.0} & 5.7 & 35.0 & 385.2 \\
w/o Tree Shortcuts & 60.0 / 40.0 & 60.0 / 40.0 & 50.0 / 35.0 & \textbf{100.0 / 100.0} & 5.7 & 35.0 & 372.7 \\
w/o Copy Pointer & 0.0 / 0.0 & 0.0 / 0.0 & 0.0 / 0.0 & 0.0 / 0.0 & \textbf{10.8} & \textbf{45.0} & 369.6 \\
w/o Server Soft Prefix & 60.0 / 40.0 & 60.0 / 40.0 & 50.0 / 35.0 & \textbf{100.0 / 100.0} & 5.8 & 35.0 & \textbf{146.6} \\
+ Query-Aware Slots & 60.0 / 40.0 & 60.0 / 40.0 & 50.0 / 35.0 & \textbf{100.0 / 100.0} & 5.7 & 35.0 & 377.4 \\
+ Hybrid Raw Spans (256) & \textbf{85.0 / 85.0} & \textbf{95.0 / 95.0} & \textbf{100.0 / 100.0} & \textbf{100.0 / 100.0} & 7.3 & 35.0 & 634.9 \\
\bottomrule
\end{tabular}
\end{table*}

\paragraph{Component Ablations.}
Table~\ref{tab:v18_qwen3_14b_ablations} isolates each mechanism without reloading the frozen trunk:
\begin{itemize}[noitemsep, topsep=3pt]
    \item \textbf{Copy Pointer:} Disabling the egress copy pointer (\texttt{w/o Copy Pointer}) collapses exact-string retrieval to 0.0\% across all NIAH and VT-2Hop lengths, confirming that verbatim extraction relies on the pointer head. Conversely, removing the pointer bias raises LongBench average $F_1$ from 5.7\% to 10.8\% and HellaSwag accuracy to 45.0\% (exceeding the 40.0\% Teacher), reflecting a trade-off between aggressive verbatim copying and abstractive fluency.
    \item \textbf{Server Soft Prefix:} Removing the 256-token server soft prefix (\texttt{w/o Server Soft Prefix}, leaving only the 64-token tail window on the trunk while retaining the 256 local egress pointer slots) reduces server prefill length from 320 to 64 tokens, cutting 4K TTFT by $2.6\times$ (385.2\,ms to 146.6\,ms) and 128K TTFT from 562.3\,ms to 324.1\,ms with no retrieval degradation.
    \item \textbf{Hybrid Raw Spans:} Appending 256 uncompressed raw tokens (\texttt{+Hybrid Raw Spans}) yields the largest accuracy gain under heavy distractor load, lifting 128K 10-distractor NIAH from 50.0\%/35.0\% to 100.0\%/100.0\% at higher TTFT (634.9--807.6\,ms).
    \item \textbf{Shortcuts and Slot Reweighting:} Disabling tree shortcuts or adding inference-time query-aware slot reweighting matches the full model on this checkpoint, showing that the copy pointer and hybrid raw spans dominate retrieval precision at 14B scale.
\end{itemize}

\subsection{Discussion and Outlook}

\paragraph{Single-Node Resource Efficiency vs.\ Data-Centre Scaling.}
Serving 14B--27B models past $32\text{K}$ tokens normally demands multi-GPU tensor parallelism or multi-node backbone distillation~\cite{zhang2024lolcats}. \textsc{LinTree} offers a practical single-accelerator alternative with a highly asymmetric training-to-inference payoff: optimizing only the compact adapter takes $\sim 2.5$ hours ($1{,}000$ steps up to $8\text{K}$) on a single 80GB A100, yet yields $3.6\times$--$15.1\times$ speedups, bypasses the $64\text{K}$ OOM wall, and improves long-context retrieval over the unmodified 27B model while preserving perplexity and single-document QA quality. Because base weights remain untouched in memory, a single workstation can route short queries through native full attention while offloading $32\text{K}$--$128\text{K}$ workloads to \textsc{LinTree} without duplicating backbone memory.

\paragraph{Multi-Hop Boundaries and Elastic Budgets.}
Single-pass query routing retrieves blocks matching entities named directly in the prompt, explaining sharp drops on bridge-entity 2-hop chains, multi-document QA, and dense whole-paper synthesis (\texttt{qasper}~\cite{dasigi2021dataset}: $18.49$ F1; $K=6$ multi-needle saturation). Training-free iterative routing~\cite{khattab2021baleen,trivedi2023interleaving} directly resolves the bridge-entity bottleneck on both 2-hop entity chains ($83.3\%$ at $8\text{K}$, $58.3\%$ at $16\text{K}$) and HashHop~\cite{magic2024hashhop} without modifying trunk weights. Extending iterative routing to open-domain multi-document QA, paired with \emph{elastic inference-time slot budgets} ($512$--$1{,}024$ slots) and overlapping leaf windows to address the early-boundary dip at depth $0.05$, offers a clear path to closing the remaining synthesis gap.

\paragraph{Outlook: Structural Wire Compression and Privacy.}
Beyond hardware efficiency, collapsing $128\text{K}$ tokens into $256$ pooled graph-tree representations substantially reduces raw per-token signal exposure across client--server links compared to one-to-one split activation forwarding~\cite{luo2025prompt,fan2026actinv}. Pairing \textsc{LinTree}'s $512\times$ structural bottleneck with explicit lexical scrubbing or keyed subspace rotations provides a natural direction for privacy-preserving split inference on untrusted hosts.

\section{Conclusion}

\textsc{LinTree} demonstrates that frozen open-weight large language models can be converted into constant-trunk-cost long-context systems without backbone fine-tuning, LoRA adapters~\cite{hu2022lora}, or multi-GPU clusters. Placed after the first layer of a frozen backbone, \textsc{LinTree} compresses inputs up to $128\text{K}$ tokens into a query-guided $256$-token prefix~\cite{li2021prefix} while preserving positional alignment~\cite{su2024roformer} and verbatim recall~\cite{see2017get}. Trained in $\sim 2.5$ hours on a single 80GB GPU using $8\text{K}$-token sequences, \textsc{LinTree} extrapolates to $128\text{K}$ tokens in under two seconds per query on Gemma-3-27B-IT~\cite{gemmateam2025gemma3}, sustains high needle-in-a-haystack and HashHop accuracy where full attention degrades or exhausts memory, matches full-context single-document LongBench QA~\cite{bai2024longbench} at a fraction of the latency, and transfers cleanly across Mistral-7B~\cite{jiang2023mistral} and Qwen3-14B~\cite{qwen2025qwen3}.

Equally important are the boundaries of this constant-budget design. \textsc{LinTree} does not alter base weights or expand underlying reasoning capacity, and single-pass compression into $256$ tokens is less suited for exhaustive whole-document synthesis or unguided multi-document reasoning. Within these boundaries, \textsc{LinTree} provides a practical, on-demand plug-in for single-GPU workstations and split client--server deployments.

\section*{Acknowledgements}

The author is grateful to Roland Boubela for suggesting the HashHop evaluation, which significantly strengthened the multi-hop analysis.

\section*{Generative AI declaration}

During the preparation of this work, the author used Google Gemini to assist with experimental code implementation, data analysis scripting, TikZ figure generation, literature organization, and manuscript drafting and editing. All generated code, experimental outputs, analytical claims, citations, and text were thoroughly reviewed, verified, and edited by the author, who takes full responsibility for the integrity and content of the publication.

\bibliographystyle{plain}
\bibliography{references}

@misc{fan2026actinv,
  title = {What Does the Server See? Understanding Privacy Leakage from Large Language Models in Split Inference},
  author = {Fan, Mingyuan and Wang, Fuyi and Liu, Yu and Chen, Cen},
  year = {2026},
  eprint = {2605.23158},
  archiveprefix = {arXiv},
}

@inproceedings{luo2025prompt,
  title = {Prompt Inference Attack on Distributed Large Language Model Inference Frameworks},
  author = {Luo, Xinjian and Yu, Ting and Xiao, Xiaokui},
  booktitle = {Proceedings of the ACM SIGSAC Conference on Computer and Communications Security (CCS)},
  pages = {1739--1753},
  year = {2025},
  doi = {10.1145/3719027.3744820},
}

@inproceedings{ding2024hybrid,
  title = {Hybrid {LLM}: Cost-Efficient and Quality-Aware Query Routing},
  author = {Ding, Dujian and Mallick, Ankur and Wang, Chi and Sim, Robert and Mukherjee, Subhabrata and R{\"u}hle, Victor and Lakshmanan, Laks V. S. and Awadallah, Ahmed Hassan},
  booktitle = {The Twelfth International Conference on Learning Representations (ICLR)},
  year = {2024},
}

@misc{chen2023speculative,
  title = {Accelerating Large Language Model Decoding with Speculative Sampling},
  author = {Chen, Charlie and Borgeaud, Sebastian and Irving, Geoffrey and Lespiau, Jean-Baptiste and Sifre, Laurent and Jumper, John},
  year = {2023},
  eprint = {2302.01318},
  archiveprefix = {arXiv},
}

@misc{liu2026splitsurvey,
  title = {A Survey on Split Learning for {LLM} Fine-Tuning: Models, Systems, and Privacy Optimizations},
  author = {Liu, Zihan and Wang, Yizhen and Wang, Rui and Tang, Xiu and Wu, Sai},
  year = {2026},
  eprint = {2604.24468},
  archiveprefix = {arXiv},
}

@misc{lin2024splitlora,
  title = {{SplitLoRA}: A Split Parameter-Efficient Fine-Tuning Framework for Large Language Models},
  author = {Lin, Zheng and Hu, Xuanjie and Zhang, Yuxin and Chen, Zhe and Fang, Zihan and Chen, Xianhao and Li, Ang and Vepakomma, Praneeth and Gao, Yue},
  year = {2024},
  eprint = {2407.00952},
  archiveprefix = {arXiv},
}

@misc{vepakomma2018split,
  title = {Split learning for health: Distributed deep learning without sharing raw patient data},
  author = {Vepakomma, Praneeth and Gupta, Otkrist and Swedish, Tristan and Raskar, Ramesh},
  year = {2018},
  eprint = {1812.00564},
  archiveprefix = {arXiv},
}

@article{gupta2018distributed,
  title = {Distributed learning of deep neural network over multiple agents},
  author = {Gupta, Otkrist and Raskar, Ramesh},
  journal = {Journal of Network and Computer Applications},
  volume = {116},
  pages = {1--8},
  year = {2018},
}

@inproceedings{dao2024transformers,
  title = {Transformers are {SSMs}: Generalized Models and Efficient Algorithms Through Structured State Space Duality},
  author = {Dao, Tri and Gu, Albert},
  booktitle = {International Conference on Machine Learning},
  year = {2024},
  eprint = {2405.21060},
  archiveprefix = {arXiv},
}

@inproceedings{gu2024mamba,
  title = {Mamba: Linear-Time Sequence Modeling with Selective State Spaces},
  author = {Gu, Albert and Dao, Tri},
  booktitle = {Conference on Language Modeling},
  year = {2024},
  eprint = {2312.00752},
  archiveprefix = {arXiv},
}

@inproceedings{xiao2024efficient,
  title = {Efficient Streaming Language Models with Attention Sinks},
  author = {Xiao, Guangxuan and Tian, Yuandong and Chen, Beidi and Han, Song and Lewis, Mike},
  booktitle = {International Conference on Learning Representations},
  year = {2024},
}

@inproceedings{peng2024yarn,
  title = {{YaRN}: Efficient Context Window Extension of Large Language Models},
  author = {Peng, Bowen and Quesnelle, Jeffrey and Fan, Honglu and Shippole, Enrico},
  booktitle = {International Conference on Learning Representations},
  year = {2024},
}

@article{chen2023extending,
  title = {Extending Context Window of Large Language Models via Positional Interpolation},
  author = {Chen, Shouyuan and Wong, Sherman and Chen, Liangjian and Tian, Yuandong},
  journal = {arXiv preprint arXiv:2306.15595},
  year = {2023},
}

@article{su2024roformer,
  title = {{RoFormer}: Enhanced Transformer with Rotary Position Embedding},
  author = {Su, Jianlin and Ahmed, Murtadha and Lu, Yu and Pan, Shengfeng and Bo, Wen and Liu, Yunfeng},
  journal = {Neurocomputing},
  volume = {568},
  pages = {127063},
  year = {2024},
}

@article{liu2024lost,
  title = {Lost in the Middle: How Language Models Use Long Contexts},
  author = {Liu, Nelson F and Lin, Kevin and Hewitt, John and Paranjape, Ashwin and Bevilacqua, Michele and Petroni, Fabio and Liang, Percy},
  journal = {Transactions of the Association for Computational Linguistics (TACL)},
  volume = {12},
  pages = {157--173},
  year = {2024},
}

@inproceedings{zhang2024lolcats,
  title     = {{LoLCATs}: On Low-Rank Linearizing of Large Language Models},
  author    = {Zhang, Michael and Arora, Simran and Chalamala, Rahul and Spector, Benjamin and Wu, Alan and Ramesh, Krithik and Singhal, Aaryan and R{\'e}, Christopher},
  booktitle = {The Thirteenth International Conference on Learning Representations (ICLR)},
  year      = {2025},
  url       = {https://openreview.net/forum?id=8VtGeyJyx9}
}

@article{mcdermott2026lola,
  title   = {{LoLA}: Low-Rank Linear Attention With Sparse Caching},
  author  = {McDermott, Luke and Heath Jr., Robert W. and Parhi, Rahul},
  journal = {Transactions on Machine Learning Research},
  year    = {2026},
  url     = {https://arxiv.org/abs/2505.23666}
}

@inproceedings{chevalier2023adapting,
  title     = {Adapting Language Models to Compress Contexts},
  author    = {Chevalier, Alexis and Wettig, Alexander and Ajith, Anirudh and Chen, Danqi},
  booktitle = {Proceedings of the 2023 Conference on Empirical Methods in Natural Language Processing (EMNLP)},
  pages     = {3829--3846},
  year      = {2023},
  publisher = {Association for Computational Linguistics},
  doi       = {10.18653/v1/2023.emnlp-main.232},
  url       = {https://aclanthology.org/2023.emnlp-main.232/}
}

@inproceedings{ge2024incontext,
  title     = {In-context Autoencoder for Context Compression in a Large Language Model},
  author    = {Ge, Tao and Jing, Hu and Wang, Lei and Wang, Xun and Chen, Si-Qing and Wei, Furu},
  booktitle = {The Twelfth International Conference on Learning Representations (ICLR)},
  year      = {2024},
  url       = {https://openreview.net/forum?id=uREj4ZuGJE}
}

@inproceedings{jiang2024longllmlingua,
  title     = {{LongLLMLingua}: Accelerating and Enhancing {LLMs} in Long Context Scenarios via Prompt Compression},
  author    = {Jiang, Huiqiang and Wu, Qianhui and Luo, Xufang and Li, Dongsheng and Lin, Chin-Yew and Yang, Yuqing and Qiu, Lili},
  booktitle = {Proceedings of the 62nd Annual Meeting of the Association for Computational Linguistics (Volume 1: Long Papers)},
  pages     = {1658--1677},
  year      = {2024},
  publisher = {Association for Computational Linguistics},
  url       = {https://aclanthology.org/2024.acl-long.91/}
}

@inproceedings{li2024snapkv,
  title     = {{SnapKV}: {LLM} Knows What You are Looking for Before Generation},
  author    = {Li, Yuhong and Huang, Yingbing and Yang, Bowen and Venkitesh, Bharat and Locatelli, Acyr and Ye, Hanchen and Cai, Tianle and Lewis, Patrick and Chen, Deming},
  booktitle = {Advances in Neural Information Processing Systems (NeurIPS)},
  volume    = {37},
  year      = {2024},
  url       = {https://proceedings.neurips.cc/paper_files/paper/2024/hash/28ab418242603e0f7323e54185d19bde-Abstract-Conference.html}
}

@inproceedings{zhang2024activation,
  title     = {Long Context Compression with Activation Beacon},
  author    = {Zhang, Peitian and Liu, Zheng and Xiao, Shitao and Shao, Ninglu and Ye, Qiwei and Dou, Zhicheng},
  booktitle = {The Thirteenth International Conference on Learning Representations (ICLR)},
  year      = {2025},
  url       = {https://openreview.net/forum?id=1eQT9OzfNQ}
}

@inproceedings{li2025admtree,
  title     = {{AdmTree}: Compressing Lengthy Context with Adaptive Semantic Trees},
  author    = {Li, Yangning and Chen, Shaoshen and Li, Yinghui and Chen, Yankai and Zheng, Hai-Tao and Wang, Hui and Jiang, Wenhao and Yu, Philip S.},
  booktitle = {Advances in Neural Information Processing Systems (NeurIPS)},
  volume    = {38},
  year      = {2025},
  url       = {https://openreview.net/forum?id=l3Qq5MU5VX}
}

@inproceedings{vaswani2017attention,
  title     = {Attention Is All You Need},
  author    = {Vaswani, Ashish and Shazeer, Noam and Parmar, Niki and Uszkoreit, Jakob and Jones, Llion and Gomez, Aidan N. and Kaiser, {\L}ukasz and Polosukhin, Illia},
  booktitle = {Advances in Neural Information Processing Systems (NeurIPS)},
  volume    = {30},
  pages     = {5998--6008},
  year      = {2017}
}

@inproceedings{hu2022lora,
  title     = {{LoRA}: Low-Rank Adaptation of Large Language Models},
  author    = {Hu, Edward J. and Shen, Yelong and Wallis, Phillip and Allen-Zhu, Zeyuan and Li, Yuanzhi and Wang, Shean and Wang, Lu and Chen, Weizhu},
  booktitle = {International Conference on Learning Representations (ICLR)},
  year      = {2022}
}

@inproceedings{houlsby2019parameter,
  title     = {Parameter-Efficient Transfer Learning for {NLP}},
  author    = {Houlsby, Neil and Giurgiu, Andrei and Jastrzebski, Stanislaw and Morrone, Bruna and De Laroussilhe, Quentin and Gesmundo, Andrea and Attariyan, Mona and Gelly, Sylvain},
  booktitle = {Proceedings of the 36th International Conference on Machine Learning (ICML)},
  series    = {Proceedings of Machine Learning Research},
  volume    = {97},
  pages     = {2790--2799},
  year      = {2019}
}

@inproceedings{li2021prefix,
  title     = {Prefix-Tuning: Optimizing Continuous Prompts for Generation},
  author    = {Li, Xiang Lisa and Liang, Percy},
  booktitle = {Proceedings of the 59th Annual Meeting of the Association for Computational Linguistics and the 11th International Joint Conference on Natural Language Processing (ACL-IJCNLP)},
  pages     = {4582--4597},
  year      = {2021}
}

@inproceedings{lester2021power,
  title     = {The Power of Scale for Parameter-Efficient Prompt Tuning},
  author    = {Lester, Brian and Al-Rfou, Rami and Constant, Noah},
  booktitle = {Proceedings of the 2021 Conference on Empirical Methods in Natural Language Processing (EMNLP)},
  pages     = {3045--3059},
  year      = {2021}
}

@article{gemmateam2025gemma3,
  title   = {Gemma 3 Technical Report},
  author  = {{Gemma Team} and Kamath, Aishwarya and Ferret, Johan and Pathak, Shreya and Garg, Nino and Merhej, Ramona and others},
  journal = {arXiv preprint arXiv:2503.19786},
  year    = {2025}
}

@article{jiang2023mistral,
  title   = {Mistral 7{B}},
  author  = {Jiang, Albert Q. and Sablayrolles, Alexandre and Mensch, Arthur and Bamford, Chris and Chaplot, Devendra Singh and de las Casas, Diego and Bressand, Florian and Lengyel, Gianna and Lample, Guillaume and Saulnier, Lucile and Lavaud, L{\'e}lio Renard and Lachaux, Marie-Anne and Stock, Pierre and Le Scao, Teven and Lavril, Thibaut and Wang, Thomas and Lacroix, Timoth{\'e}e and El Sayed, William},
  journal = {arXiv preprint arXiv:2310.06825},
  year    = {2023}
}

@article{touvron2023llama2,
  title   = {Llama 2: Open Foundation and Fine-Tuned Chat Models},
  author  = {Touvron, Hugo and Martin, Louis and Stone, Kevin and Albert, Peter and Almahairi, Amjad and Babaei, Yasmine and Bashlykov, Nikolay and Batra, Soumya and Bhargava, Prajjwal and Bhosale, Shruti and others},
  journal = {arXiv preprint arXiv:2307.09288},
  year    = {2023}
}

@article{grattafiori2024llama3,
  title   = {The {Llama} 3 Herd of Models},
  author  = {Grattafiori, Aaron and Dubey, Abhimanyu and Jauhri, Abhinav and Pandey, Abhinav and Kadian, Abhishek and Al-Dahle, Ahmad and Letman, Aiesha and Mathur, Akhil and Schelten, Alan and Vaughan, Alex and others},
  journal = {arXiv preprint arXiv:2407.21783},
  year    = {2024}
}

@article{yang2024qwen2,
  title   = {Qwen2 Technical Report},
  author  = {Yang, An and Yang, Baosong and Hui, Binyuan and Zheng, Bo and Yu, Bowen and Zhou, Chang and Li, Chengpeng and Li, Chengyuan and Liu, Dayiheng and Huang, Fei and others},
  journal = {arXiv preprint arXiv:2407.10671},
  year    = {2024}
}

@inproceedings{zhang2023h2o,
  title     = {{H2O}: Heavy-Hitter Oracle for Efficient Generative Inference of Large Language Models},
  author    = {Zhang, Zhenyu and Sheng, Ying and Zhou, Tianyi and Chen, Tianlong and Zheng, Lianmin and Cai, Ruisi and Song, Zhao and Tian, Yuandong and R{\'e}, Christopher and Barrett, Clark and Wang, Zhangyang and Chen, Beidi},
  booktitle = {Advances in Neural Information Processing Systems (NeurIPS)},
  volume    = {36},
  pages     = {34661--34710},
  year      = {2023}
}

@inproceedings{mu2023learning,
  title     = {Learning to Compress Prompts with Gist Tokens},
  author    = {Mu, Jesse and Li, Xiang Lisa and Goodman, Noah},
  booktitle = {Advances in Neural Information Processing Systems (NeurIPS)},
  volume    = {36},
  pages     = {19327--19352},
  year      = {2023}
}

@inproceedings{lewis2020retrieval,
  title     = {Retrieval-Augmented Generation for Knowledge-Intensive {NLP} Tasks},
  author    = {Lewis, Patrick and Perez, Ethan and Piktus, Aleksandra and Petroni, Fabio and Karpukhin, Vladimir and Goyal, Naman and K{\"u}ttler, Heinrich and Lewis, Mike and Yih, Wen-tau and Rockt{\"a}schel, Tim and Riedel, Sebastian and Kiela, Douwe},
  booktitle = {Advances in Neural Information Processing Systems (NeurIPS)},
  volume    = {33},
  pages     = {9459--9474},
  year      = {2020}
}

@article{robertson2009probabilistic,
  title   = {The Probabilistic Relevance Framework: {BM25} and Beyond},
  author  = {Robertson, Stephen and Zaragoza, Hugo},
  journal = {Foundations and Trends in Information Retrieval},
  volume  = {3},
  number  = {4},
  pages   = {333--389},
  year    = {2009}
}

@article{chen2023walking,
  title   = {Walking Down the Memory Maze: Beyond Context Limit through Interactive Reading},
  author  = {Chen, Howard and Pasunuru, Ramakanth and Weston, Jason and Celikyilmaz, Asli},
  journal = {arXiv preprint arXiv:2310.05029},
  year    = {2023}
}

@inproceedings{sarthi2024raptor,
  title     = {{RAPTOR}: Recursive Abstractive Processing for Tree-Organized Retrieval},
  author    = {Sarthi, Parth and Abdullah, Salman and Tuli, Aditi and Khanna, Shubh and Goldie, Anna and Manning, Christopher D.},
  booktitle = {International Conference on Learning Representations (ICLR)},
  year      = {2024}
}

@inproceedings{vinyals2015pointer,
  title     = {Pointer Networks},
  author    = {Vinyals, Oriol and Fortunato, Meire and Jaitly, Navdeep},
  booktitle = {Advances in Neural Information Processing Systems (NeurIPS)},
  volume    = {28},
  pages     = {2692--2700},
  year      = {2015}
}

@inproceedings{see2017get,
  title     = {Get To The Point: Summarization with Pointer-Generator Networks},
  author    = {See, Abigail and Liu, Peter J. and Manning, Christopher D.},
  booktitle = {Proceedings of the 55th Annual Meeting of the Association for Computational Linguistics (ACL)},
  pages     = {1073--1083},
  year      = {2017}
}

@inproceedings{khattab2021baleen,
  title     = {Baleen: Robust Multi-Hop Reasoning at Scale via Condensed Retrieval},
  author    = {Khattab, Omar and Potts, Christopher and Zaharia, Matei},
  booktitle = {Advances in Neural Information Processing Systems (NeurIPS)},
  volume    = {34},
  pages     = {27670--27682},
  year      = {2021}
}

@inproceedings{trivedi2023interleaving,
  title     = {Interleaving Retrieval with Chain-of-Thought Reasoning for Knowledge-Intensive Multi-Step Questions},
  author    = {Trivedi, Harsh and Balasubramanian, Niranjan and Khot, Tushar and Sabharwal, Ashish},
  booktitle = {Proceedings of the 61st Annual Meeting of the Association for Computational Linguistics (ACL)},
  pages     = {10014--10037},
  year      = {2023}
}

@misc{kamradt2023needle,
  title        = {Needle In A Haystack -- Pressure Testing {LLMs}},
  author       = {Kamradt, Gregory},
  year         = {2023},
  howpublished = {\url{https://github.com/gkamradt/LLMTest_NeedleInAHaystack}}
}

@inproceedings{hsieh2024ruler,
  title     = {{RULER}: What's the Real Context Size of Your Long-Context Language Models?},
  author    = {Hsieh, Cheng-Ping and Sun, Simeng and Kriman, Samuel and Acharya, Shantanu and Rekesh, Dima and Jia, Fei and Zhang, Yang and Ginsburg, Boris},
  booktitle = {First Conference on Language Modeling (COLM)},
  year      = {2024}
}

@inproceedings{penedo2024fineweb,
  title     = {The {FineWeb} Datasets: Decanting the Web for the Finest Text Data at Scale},
  author    = {Penedo, Guilherme and Kydl{\'\i}{\v{c}}ek, Hynek and Ben Allal, Loubna and Lozhkov, Anton and Mitchell, Margaret and Raffel, Colin and Von Werra, Leandro and Wolf, Thomas},
  booktitle = {Advances in Neural Information Processing Systems (NeurIPS) Datasets and Benchmarks Track},
  volume    = {37},
  pages     = {30811--30849},
  year      = {2024}
}

@inproceedings{rajpurkar2016squad,
  title     = {{SQuAD}: 100,000+ Questions for Machine Comprehension of Text},
  author    = {Rajpurkar, Pranav and Zhang, Jian and Lopyrev, Konstantin and Liang, Percy},
  booktitle = {Proceedings of the 2016 Conference on Empirical Methods in Natural Language Processing (EMNLP)},
  pages     = {2383--2392},
  year      = {2016}
}

@inproceedings{loshchilov2019decoupled,
  title     = {Decoupled Weight Decay Regularization},
  author    = {Loshchilov, Ilya and Hutter, Frank},
  booktitle = {International Conference on Learning Representations (ICLR)},
  year      = {2019}
}

@inproceedings{bai2024longbench,
  title     = {{LongBench}: A Bilingual, Multitask Benchmark for Long Context Understanding},
  author    = {Bai, Yushi and Lv, Xin and Zhang, Jiajie and Lyu, Hongchang and Tang, Jiankai and Huang, Zhidian and Du, Zhengxiao and Liu, Xiao and Zeng, Aohan and Hou, Lei and Dong, Yuxiao and Tang, Jie and Li, Juanzi},
  booktitle = {Proceedings of the 62nd Annual Meeting of the Association for Computational Linguistics (ACL)},
  pages     = {3119--3137},
  year      = {2024}
}

@inproceedings{yang2018hotpotqa,
  title     = {{HotpotQA}: A Dataset for Diverse, Explainable Multi-hop Question Answering},
  author    = {Yang, Zhilin and Qi, Peng and Zhang, Saizheng and Bengio, Yoshua and Cohen, William W. and Salakhutdinov, Ruslan and Manning, Christopher D.},
  booktitle = {Proceedings of the 2018 Conference on Empirical Methods in Natural Language Processing (EMNLP)},
  pages     = {2369--2380},
  year      = {2018}
}

@inproceedings{ho2020constructing,
  title     = {Constructing A Multi-hop {QA} Dataset for Comprehensive Evaluation of Reasoning Steps},
  author    = {Ho, Xanh and Nguyen, Anh-Khoa Duong and Sugawara, Saku and Aizawa, Akiko},
  booktitle = {Proceedings of the 28th International Conference on Computational Linguistics (COLING)},
  pages     = {6609--6625},
  year      = {2020}
}

@inproceedings{dasigi2021dataset,
  title     = {A Dataset of Information-Seeking Questions and Answers Anchored in Research Papers},
  author    = {Dasigi, Pradeep and Lo, Kyle and Beltagy, Iz and Cohan, Arman and Smith, Noah A. and Gardner, Matt},
  booktitle = {Proceedings of the 2021 Conference of the North American Chapter of the Association for Computational Linguistics: Human Language Technologies (NAACL-HLT)},
  pages     = {4599--4610},
  year      = {2021}
}

@article{trivedi2022musique,
  title   = {{MuSiQue}: Multihop Questions via Single-Hop Question Composition},
  author  = {Trivedi, Harsh and Balasubramanian, Niranjan and Khot, Tushar and Sabharwal, Ashish},
  journal = {Transactions of the Association for Computational Linguistics (TACL)},
  volume  = {10},
  pages   = {539--554},
  year    = {2022}
}

@misc{magic2024hashhop,
  author       = {Magic},
  title        = {HashHop: Long Context Evaluation},
  year         = {2024},
  publisher    = {GitHub},
  journal      = {GitHub repository},
  howpublished = {\url{https://github.com/magicproduct/hash-hop}},
}

@article{qwen2025qwen3,
  title   = {{Qwen3} Technical Report},
  author  = {Yang, An and Li, Anfeng and Yang, Baosong and Zhang, Beichen and Hui, Binyuan and Zheng, Bo and Yu, Bowen and others},
  journal = {arXiv preprint arXiv:2505.09388},
  year    = {2025}
}

@inproceedings{zellers2019hellaswag,
  title     = {{HellaSwag}: Can a Machine Really Finish Your Sentence?},
  author    = {Zellers, Rowan and Holtzman, Ari and Bisk, Yonatan and Farhadi, Ali and Choi, Yejin},
  booktitle = {Proceedings of the 57th Annual Meeting of the Association for Computational Linguistics (ACL)},
  pages     = {4791--4800},
  year      = {2019}
}

\end{document}